\documentclass[conference]{IEEEtran}
\IEEEoverridecommandlockouts
\usepackage{cite}
\usepackage[size=smaller]{caption}
\usepackage{amsmath,amssymb,amsfonts, bbm}
\usepackage{subcaption}
\usepackage{stfloats} 
\usepackage{booktabs} 
\usepackage{graphicx}
\usepackage{textcomp}
\usepackage{xcolor}
\usepackage{array}
\usepackage{url}
\usepackage{multirow}
\usepackage{booktabs}
\usepackage[ruled,vlined]{algorithm2e}
\usepackage{multicol}
\usepackage{algpseudocode}

\def\BibTeX{{\rm B\kern-.05em{\sc i\kern-.025em b}\kern-.08em
    T\kern-.1667em\lower.7ex\hbox{E}\kern-.125emX}}
\begin{document}

\title{
Spike-FL: Open-Source Federated Learning Framework for Spiking Neural Networks\thanks{This work was supported by the French National Research Agency (ANR) through the European CHIST-ERA program under the project TruBrain (Grant N$^{\mbox{\scriptsize o}}$ ANR-23-CHR4-0004-01).}
}



\author{
    \IEEEauthorblockN{
        Ioannis Kaskampas\IEEEauthorrefmark{1}, Zalfa Jouni\IEEEauthorrefmark{1}, Spyridon Raptis\IEEEauthorrefmark{1}, Ihsen Alouani\IEEEauthorrefmark{2} and Haralampos-G. Stratigopoulos\IEEEauthorrefmark{1}}\IEEEauthorblockA{\IEEEauthorrefmark{1}\small{Sorbonne Universit\'{e}, CNRS, LIP6, Paris, France}\\}\IEEEauthorblockA{\IEEEauthorrefmark{2}\small{CSIT, Queen’s University Belfast, Belfast, UK}}}

\maketitle

\begin{abstract}

We introduce \textit{Spike-FL}, a Federated Learning (FL) framework for Spiking Neural Networks (SNNs), the fundamental computational model underlying neuromorphic computing. \textit{Spike-FL} enables multiple entities performing a neuromorphic task to collaboratively train a shared model without exchanging their local data. By leveraging data distributed across entities, FL effectively exploits a larger and more diverse dataset, potentially improving model generalization while preserving local data privacy. \textit{Spike-FL} supports the major FL architectures, including centralized, hierarchical, asynchronous, heterogeneous, and vertical FL, as well as all feasible combinations thereof. It accommodates both Independent and Identically Distributed (IID) and non-IID data distributions, enabling the evaluation of FL under diverse data-partitioning scenarios. It integrates three widely used SNN frameworks, namely snnTorch, Lava/SLAYER, and Brian 2, and supports the three main SNN training approaches, namely surrogate-gradient backpropagation, Artificial Neural Network (ANN)-to-SNN conversion, and Spike-Timing-Dependent Plasticity (STDP). This broad range of configurations provides a comprehensive entry point for exploring SNN-based FL within a single framework. Users can configure and launch an FL experiment through a single command-line instruction, using a set of flags to specify the FL architecture and associated parameters. \textit{Spike-FL} is released as open-source software and is available at \url{https://github.com/iKaskampas/Spike-FL}. The repository also includes several SNN models trained on neuromorphic datasets, achieving competitive accuracy and providing reference baselines for evaluating the performance of FL experiments.

\end{abstract}


\section{Introduction}
\label{sec:introduction}

\begin{table*}[!t]
\centering
\caption{FL design axes and configurations.}
\label{tab:fl_dimensions}
\renewcommand{\arraystretch}{1.25}
\begin{tabular}{|p{4.0cm}|p{3.8cm}|p{8.5cm}|}
\hline
\textbf{Design Axes} & \textbf{Configurations} & \textbf{Description} \\ \hline

Data distribution &
Independent and Identically Distributed (IID)/Non-IID &
IID setting assumes similar data distributions across clients, whereas non-IID setting involves statistically heterogeneous local datasets. \\ \hline

Communication and aggregation topology &
Centralized/Hierarchical 
&
Centralized FL relies on a single aggregation central server, while hierarchical FL introduces intermediate edge aggregators between clients and the cloud server. 
\\ \hline

Client synchronization &
Synchronous/Asynchronous &
In synchronous FL, the server waits for all selected clients before aggregation, whereas, in asynchronous FL, the server aggregates client updates as they arrive and distributes the updated global model to the clients that have participated up to that point, potentially weighting their contributions according to a client utility coefficient, without requiring all selected clients to complete their local training. \\ \hline


Client resources &
Homogeneous/Heterogeneous &
Homogeneous FL assumes that clients have the same or comparable resources, including training hardware with similar computational and memory capabilities and energy constraints, underlying SNN software framework, SNN training algorithm, and communication resources, while heterogeneous FL involves clients with varying resources. \\ \hline


Feature partitioning across clients&
Horizontal/Vertical &
Horizontal FL assumes clients share the same feature spaces but hold different dataset samples, whereas vertical FL assumes clients share the same samples but possess different subsets of the feature space.  \\ \hline

\end{tabular}
\end{table*}

The growing use of Artificial Intelligence (AI) comes with increasing computational requirements and energy consumption, motivating research into more energy-efficient computing architectures. Neuromorphic computing addresses this challenge by drawing inspiration from the operation of the biological brain. Spiking Neural Networks (SNNs) serve as the fundamental computational model underlying neuromorphic computing~\cite{Ma97,RoJaPa19}. 

As with any AI model, successful SNN training relies on the availability of a sufficiently large and diverse training dataset. In centralized learning, a single entity, such as an individual, an institution, or an edge device, trains a model using its locally available data which may be limited in terms of size and diversity. Conversely, collecting and sharing data from multiple entities on a central server may conflict with privacy requirements or data-sharing restrictions encountered in many applications. Federated Learning (FL) has emerged as a solution to this challenge, enabling multiple participants, referred to as clients, to collaboratively train a shared model without exchanging their local training datasets~\cite{mcmahan2017communication,kairouz2021advances}. By leveraging data distributed across multiple clients, FL can potentially improve model generalization compared with models trained independently by individual clients. In a basic FL architecture, each client trains a local model using its own dataset and communicates its model weights or weight updates to a trusted central server. The server aggregates the contributions from participating clients to produce an updated global model, which is then sent back to the clients for subsequent training rounds. This process enables collaborative learning from distributed datasets while keeping raw training data local, thereby reducing the need to share sensitive information with other participants or a central server.

In practice, FL architectures can be characterized along several design axes: data distribution across clients, communication and aggregation topology connecting clients and the server, client synchronization, client resources, and feature partitioning across clients, as summarized in Table~\ref{tab:fl_dimensions}. Each design axis encompasses different configurations, and different combinations of these configurations can be adopted to construct an FL architecture. The configurations associated with each design axis are briefly described in Table~\ref{tab:fl_dimensions} and will be discussed in greater detail in Section~\ref{sec:algorithms}.

\begin{table}[!t]
\centering
\footnotesize
\setlength{\tabcolsep}{1.25pt}
\renewcommand{\arraystretch}{1.1}
\newcommand{\rot}[1]{\rotatebox{90}{#1}}

\caption{Literature survey on FL  for SNNs. $^\dagger$Decentralized topology without a central server, in which an elected leader coordinates the process.}
\label{tab:related}

\begin{tabular}{l | cccccccc | ccc | c | cc | c}
\toprule
& 
\multicolumn{8}{c|}{\textbf{FL architecture}} &
\multicolumn{3}{c|}{\textbf{Training}} &
&
\multicolumn{2}{c|}{\textbf{Evaluation}} &
\\

\textbf{Framework/Method} 
& \rot{Basic}
& \rot{Asynchronous}
& \rot{Hierarchical}
& \rot{Vertical}
& \rot{Non-IID}
& \rot{SNN framework heterogeneity}
& \rot{SNN training algorithm heterogeneity}
& \rot{SNN model heterogeneity}
& \rot{Backpropagation}
& \rot{STDP}
& \rot{ANN-to-SNN}
& \rot{Multiple SNN framework support}
& \rot{Neuromorphic datasets}
& \rot{Number of datasets}
& \rot{Open-source} \\
\midrule

FL-SNN \cite{SkJaSi20}
& \checkmark & -- & -- & -- & \checkmark & -- & -- & --
& -- & -- & --
& -- & 1 & 1 & \checkmark \\

FedSNN \cite{venkatesha2021federated}
& \checkmark & \checkmark & -- & -- & \checkmark & -- & -- & --
& \checkmark & -- & --
& -- & -- & 2 & \checkmark \\

LFNL$^\dagger$ \cite{yang2022lead}
& \checkmark & \checkmark & -- & -- & \checkmark & -- & -- & --
& \checkmark & -- & --
& -- & -- & 5 & \checkmark \\

FedSNN-NRFE \cite{XZLKNXW22}
& \checkmark & -- & -- & -- & \checkmark & -- & -- & --
& \checkmark & -- & --
& -- & -- & 1 & -- \\

AdaFedAsy \cite{wang2023efficient}
& -- & \checkmark & -- & -- & \checkmark & -- & -- & --
& \checkmark & -- & --
& -- & -- & 4 & -- \\

HFedSNN \cite{aouedi2023hfedsnn}
& \checkmark & -- & \checkmark & -- & \checkmark & -- & -- & --
& \checkmark & -- & --
& -- & -- & 2 & -- \\

\cite{TSKKND23}
& \checkmark & -- & -- & -- & \checkmark & -- & \checkmark
& -- & \checkmark & -- & --
& -- & 1 & 2 & -- \\

\cite{HaFuZh23}
& \checkmark & -- & -- & -- & \checkmark & -- & -- & --
& \checkmark & -- & --
& -- & -- & 2 & -- \\

\cite{ZLLZ24}
& \checkmark & -- & -- & -- & \checkmark & -- & -- & --
& -- & \checkmark & --
& -- & -- & 2 & -- \\

HDSFL \cite{xie2024federated}
& \checkmark & -- & -- & -- & -- & -- & -- & --
& \checkmark & -- & --
& -- & -- & 4 & -- \\

SFedCA \cite{zhan2025sfedca}
& \checkmark & -- & -- & -- & \checkmark & -- & -- & --
& \checkmark & -- & --
& -- & -- & 3 & -- \\

FedLEC \cite{yu2024exploiting}
& \checkmark & -- & -- & -- & \checkmark & -- & -- & --
& \checkmark & -- & --
& -- & 2 & 5 & \checkmark \\

\cite{10.1007/978-3-031-82240-7_7}
& \checkmark & -- & -- & -- & \checkmark & -- & \checkmark & --
& \checkmark & -- & --
& -- & -- & 1 & -- \\

VFL-SNN \cite{abbasihafshejani2025spiking}
& -- & -- & -- & \checkmark & -- & -- & --
& -- & \checkmark & -- & --
& -- & -- & 2 & -- \\

\cite{RSLB25} 
& -- & \checkmark & -- & -- & -- & -- & -- & --
& -- & \checkmark & --
& -- & -- & -- & -- \\

PEARL \cite{11432707}
& \checkmark & -- & -- & -- & -- & -- & -- & --
& -- & \checkmark & --
& -- & -- & 1 & -- \\

\cite{10.3389/fnins.2026.1827009}
& \checkmark & -- & -- & -- & \checkmark & -- & -- & --
& \checkmark & -- & --
& -- & -- & 1 & -- \\

SpikeFed \cite{ZORSDZ26}
& \checkmark & -- & -- & -- & -- & -- & -- & --
& \checkmark & -- & --
& -- & 1 & 1 & -- \\

SFedHIFI \cite{tao2026sfedhifi}
& \checkmark & -- & -- & -- & \checkmark & -- & -- & \checkmark
& \checkmark & -- & --
& -- & -- & 3 & \checkmark \\

AS-FedBridge \cite{li2026fedbridge}
& \checkmark & -- & -- & -- & \checkmark & -- & \checkmark & --
& \checkmark & -- & --
& -- & 1 & 4 & -- \\

FedTA \cite{karilanova2026fedta}
& \checkmark & -- & -- & -- & \checkmark & -- & -- & --
& \checkmark & -- & --
& -- & 2 & 2 & -- \\

FLTS \cite{nguyen2024flts}
& \checkmark & -- & -- & -- & -- & -- & -- & --
& \checkmark & -- & --
& -- & -- & 1 & -- \\

SURFS \cite{aouedi2024surfs}
& \checkmark & -- & \checkmark & -- & \checkmark & -- & -- & --
& \checkmark & -- & --
& -- & -- & 1 & -- \\

FedSFA \cite{evelyn2026fedsfa}
& \checkmark & -- & -- & -- & \checkmark & -- & -- & --
& \checkmark & -- & --
& -- & 2 & 5 & -- \\

\midrule
\textbf{Spike-FL} & \checkmark & \checkmark & \checkmark & \checkmark & \checkmark
& \checkmark & \checkmark & \checkmark
& \checkmark & \checkmark & \checkmark
& \checkmark & 4 & 5 & \checkmark \\

\bottomrule
\end{tabular}
\end{table}

General-purpose FL frameworks, such as Flower~\cite{beutel2022flowerfriendlyfederatedlearning} and FedML~\cite{he2020fedmlresearchlibrarybenchmark}, provide infrastructure for client coordination and model-update aggregation. However, their integration with SNNs requires adaptations to the client-side training workflow. Several studies have investigated different FL architectures for SNNs, as summarized in Table~\ref{tab:related}. The vast majority focus on the basic FL architecture built with the default configurations, e.g., centralized, synchronous, homogeneous, and horizontal, with surrogate-gradient backpropagation~\cite{Neftci19} as the underlying training algorithm. Other configurations, including asynchronous, hierarchical, vertical, and heterogeneous FL, remain comparatively underexplored. The same applies to alternative SNN training approaches, such as Spike-Timing-Dependent Plasticity (STDP)~\cite{MaGeSj12,DiehlCook15} and Artificial Neural Network (ANN)-to-SNN~\cite{sengupta2019going} conversion. Notably, none of the existing frameworks supports clients using different SNN training framework backends. Furthermore, most frameworks have neither been evaluated on native neuromorphic datasets nor released as open-source.

In this work, we introduce \textit{Spike-FL}, an open-source framework for developing and evaluating FL architectures for SNNs. \textit{Spike-FL} integrates all design axes and their corresponding configurations listed in Table~\ref{tab:fl_dimensions}, as well as their possible combinations, within a unified framework. It supports several popular SNN training frameworks, including snnTorch~\cite{eshraghian2023trainingspikingneuralnetworks}, Lava/SLAYER~\cite{lava,shor18}, and Brian 2~\cite{Stimberg19}, along with all main SNN training algorithms, including surrogate-gradient backpropagation, STDP, and ANN-to-SNN conversion. \textit{Spike-FL} can accommodate heterogeneous client configurations, allowing clients to use different SNN training frameworks, training algorithms, and models (if applicable by the aggregation method). Users can launch an FL experiment with a single command by specifying the FL architecture and its relevant parameters, the SNN model, and the dataset through command-line flags. The repository also provides pre-trained SNN models achieving state-of-the-art accuracy on five datasets spanning static images, event-based vision, and auditory spike data. These comprise MNIST~\cite{LeCoBu98} and four popular neuromorphic datasets: N-MNIST~\cite{OJCT15}, IBM DVS Gesture~\cite{ATBM17}, CIFAR10-DVS~\cite{10.3389/fnins.2017.00309}, and Spiking Heidelberg Digits (SHD)~\cite{heidelberg}. These SNN models enable users to readily explore different FL configurations and compare the accuracy of the resulting global models against a centralized baseline trained on the combined datasets of all clients. \textit{Spike-FL} is implemented as a standalone codebase. The source code is available at \url{https://github.com/iKaskampas/Spike-FL}. 

The rest of the article is structured as follows. Section  \ref{sec:snn_background} provides background on SNNs, covering their fundamental operating principles, training methods, and existing training frameworks. Section \ref{sec:algorithms} introduces the FL architectures supported by \textit{Spike-FL}. Section \ref{sec:FLframework_overview} presents the \textit{Spike-FL} design. Section \ref{sec:case_studies} presents the case studies used to demonstrate the framework, while Section \ref{sec:results} reports the evaluation results. Finally, Section \ref{sec:conclusion} concludes this article.  


\section{SNN background}
\label{sec:snn_background}

\subsection{SNN overview}

Compared to ANNs, SNNs process information through discrete spikes, or events, rather than continuous activations, more closely resembling the behavior of biological neural networks~\cite{gerstner2014neuronal}. Information is encoded in the timing or firing rate of spikes, introducing an explicit temporal dimension and enabling direct interfacing with event-based sensors, such as Dynamic Vision Sensors (DVS) \cite{4444573, 9138762} and silicon cochleas \cite{chan2007aer}. 

The energy-efficiency advantage of SNNs over conventional ANNs stems from their sparse spiking activity, the fact that neurons remain idle in the absence of incoming spikes, and the replacement of computationally expensive multiplications with less costly additions in hardware implementations. 

Nowadays, there is growing research interest in designing neuromorphic hardware architectures that exploit these properties to efficiently execute SNNs, making SNNs attractive for resource-constrained devices and edge applications. Examples of neuromorphic hardware platforms include Loihi~\cite{davies2018loihi}, TrueNorth~\cite{7229264}, SpiNNaker~\cite{FGTP14, pedersen2019spinnaker}, BrainScaleS-2~\cite{pehle2022brainscales}, and DYNAP-SE2 \cite{Richter_2024}. Open-source FPGA-based implementations are also available, including Spiker+ \cite{carpegna2025spikerplus} and SNN2Bitstream \cite{ZKPS26}.

SNNs adopt the same network architectures as ANNs, including fully connected, convolutional, and recurrent networks, with neurons interconnected through synaptic weights. The main distinction lies in the neuron model. Spiking neurons maintain an internal state, represented by their membrane potential, which evolves over time in response to incoming spikes from pre-synaptic neurons and the neuron's intrinsic dynamics. The weighted contributions of incoming spikes are integrated into the membrane potential. Between spikes, the membrane potential decays towards its resting or reset potential, a process known as leakage. When the membrane potential reaches a pre-defined neuron firing threshold, the neuron generates a spike that is propagated to its postsynaptic neurons. Following spike generation, the membrane potential is reset, allowing the neuron to resume integration. A refractory period may also be incorporated into the neuron model, during which the neuron is temporarily prevented from firing again.

Among the various spiking neuron models, the leaky integrate-and-fire (LIF) model \cite{gerstner2002spiking} is widely adopted due to its simplicity and computational efficiency, making it particularly suitable for resource-constrained neuromorphic hardware. Each incoming spike triggers the accumulation of its associated signed synaptic weight into the postsynaptic membrane potential. This replaces the multiply-accumulate in conventional ANN synaptic operations with a conditional addition, thereby reducing hardware computational overhead. The neuron updates its membrane potential to account for leakage and compares it against the firing threshold, generating an output spike and resetting its potential when the threshold is reached. All these operations can be implemented efficiently using adders, registers, and comparators. An alternative is the spike response model (SRM) \cite{gerstner2002spiking}, which describes neuronal dynamics through time-dependent response kernels representing the effects of incoming spikes and the neuron's own previous spikes. Although SRM offers flexibility in modeling synaptic dynamics and refractoriness, evaluating its response kernels may require additional arithmetic operations, memory, and temporal state management. Other models offer different trade-offs between computational complexity and biological realism. The Izhikevich model \cite{izhikevich2003simple} captures a wider range of neuronal firing patterns through a system of coupled differential equations, while the Hodgkin–Huxley \cite{HoHu52} model describes neuronal excitability in greater biophysical detail by modeling ionic currents and membrane conductances, at a substantially higher computational cost. Overall, LIF provides an attractive balance between functionality and implementation efficiency, whereas SRM, Izhikevich, and Hodgkin–Huxley models may be preferable when richer temporal dynamics or more biologically detailed behavior is required.

The input to an SNN is an event stream that can be for example captured by a sensor, such as a DVS. In a DVS, each pixel responds asynchronously to changes in brightness, generating events when the change exceeds a predefined threshold. An event is characterized by the pixel spatial coordinates $(x,y)$, timestamp $t$, and polarity $p\in\{-1,+1\}$ indicating a decrease or increase in intensity, respectively. Consequently, pixels in regions with little or no brightness change generate few or no events, resulting in typically sparse spiking activity that can reduce energy consumption by avoiding unnecessary computations. Alternatively,  static frames can be converted into spike trains using an encoding scheme such as Poisson encoding, in which higher pixel intensity values correspond to higher spike firing rates. The network processes the input over a simulation window of $T$ timesteps. For classification, the output can be decoded using the firing activity of the output neurons. For example, when each output neuron corresponds to a class, the predicted class is the one with the highest spike count. 

\subsection{SNN training methods}
\label{sec:trainingalgorithms}

The main approaches to training SNNs can be broadly classified into direct surrogate-gradient backpropagation, local learning rules such as STDP, and indirect training through ANN-to-SNN conversion \cite{yi2023learning}.

\subsubsection{Surrogate-gradient backpropagation~\cite{Neftci19}}

Training an SNN with backpropagation requires computing gradients through the spike-generation operation. However, the hard threshold function in spiking neurons has a zero derivative away from the threshold and is not differentiable at the threshold. Surrogate-gradient methods address this problem by replacing the derivative of the spike function with a smooth approximation during the backward pass, while keeping the discrete spike function during the forward pass. Backpropagation Through Time (BPTT) accounts for the temporal dependence of the neuron states by propagating loss gradients backward through the sequence of timesteps. Batch Normalization Through Time (BNTT)~\cite{kim2021revisitingbatchnormalizationtraining} can be integrated into this training procedure. BNTT adapts batch normalization to SNNs by learning separate normalization parameters for each simulation timestep. This accounts for the variation of spike activity across the temporal window.

\subsubsection{STDP~\cite{MaGeSj12,DiehlCook15}}\label{subsubsec:STDP}
 
During training, the network self-organizes without external supervision or reward signals. Synaptic changes are governed by the STDP mechanism, where weight updates depend on the relative timing of pre- and post-synaptic spikes, denoted by $t_{\mathrm{pre}}$ and $t_{\mathrm{post}}$, respectively. In a common pair-based STDP rule, a presynaptic spike occurring shortly before a postsynaptic spike strengthens the synapse,
while the reverse order weakens it. The corresponding weight change is expressed as a function of
$\Delta t = t_{\mathrm{post}} - t_{\mathrm{pre}}$ 

\begin{equation}
\begin{split}
\Delta w_{syn}(\Delta t) & = \begin{cases} 
\! A^+ x_{\mathrm{pre}}(t_{\mathrm{post}}) & \text{if } \Delta t > 0 \\
\! -A^- x_{\mathrm{post}}(t_{\mathrm{pre}}) & \text{if } \Delta t < 0
\end{cases}
\\
&=\begin{cases} 
\! A^+ \exp\left(-\frac{\Delta t}{\tau^+}\right) & \text{if } \Delta t > 0 \\
\! -A^- \exp\left(\frac{\Delta t}{\tau^-}\right) & \text{if } \Delta t < 0
\end{cases}
\end{split},
\label{eq:stdp}
\end{equation}

\noindent Here, $x_{\mathrm{pre}}(t)=\exp\left(-\frac{t-t_{\mathrm{pre}}}{\tau^+}\right)$ and $x_{\mathrm{post}}(t)=\exp\left(-\frac{t-t_{\mathrm{post}}}{\tau^-}\right)$
are the pre-synaptic and post-synaptic traces, respectively. $\Delta t>0$ corresponds to potentiation (strengthening the weight) and $\Delta t<0$ corresponds to depression (decreasing the weight).

\subsubsection{ANN-to-SNN conversion~\cite{sengupta2019going}}

In this approach, a conventional ANN is first trained using backpropagation and is then converted into an SNN. The conversion maps the trained weights and sets the neuron parameters so that the spiking responses approximate the ANN activations. The approximation depends on the conversion method and the number of simulation timesteps. We use two conversion methods. QCFS~\cite{bu2022optimal} replaces the ReLU activation of the ANN with a quantization-clip-floor-shift function during ANN training, so that the trained activations already match the discrete spike counts that an integrate-and-fire neuron can produce within $T$ timesteps. The ANN weights are then transferred to the SNN without further adjustment. The conversion procedure of Sinabs~\cite{sinabs} instead converts a pre-trained ReLU-based ANN into an SNN by replacing ReLU activations with spiking neuron layers (typically LIF), while using weight normalization to align the ANN activation scales with the SNN firing thresholds.

\subsection{SNN software frameworks}
\label{subsec:snn-frameworks}

Several open-source frameworks have been developed for SNN design, training, and simulation \cite{manna2023frameworks}, including SLAYER \cite{shor18},  snnTorch~\cite{eshraghian2023trainingspikingneuralnetworks}, Lava \cite{lava}, Brian 2 ~\cite{Stimberg19}, SpikingJelly~\cite{fang2023spikingjelly}, Norse~\cite{pehle2021norse}, BindsNET~\cite{hazan2018bindsnet}, and SpykeTorch \cite{mozafari2019spyketorch}, among others. In the following, we provide a short description of snnTorch, Lava/SLAYER, and Brian 2, which are integrated into \textit{Spike-FL}.

\subsubsection{snnTorch~\cite{eshraghian2023trainingspikingneuralnetworks}}

snnTorch is a PyTorch-based library that provides spiking neuron models and surrogate-gradient functions for gradient-based learning. Its integration with PyTorch allows spiking neurons to be combined with standard neural network layers, loss functions, and optimizers.

\subsubsection{Lava~\cite{lava}}

Lava is a framework for developing neuro-inspired applications, developed by Intel’s Neuromorphic Computing Lab (NCL). It supports execution on conventional CPUs and GPUs, as well as deployment on Intel’s Loihi neuromorphic processors. We use the \texttt{lava-dl} package, in particular its SLAYER modules, for training of SNN models offline before deployment on neuromorphic hardware. SLAYER provides trainable spiking network components and supports various neuron models and network architectures.

\subsubsection{Brian 2~\cite{Stimberg19}}

Brian~2 is a simulator that allows neuron and synapse models to be defined directly through equations. It provides flexibility in specifying membrane dynamics, synaptic interactions, and plasticity rules. We use Brian~2 for training SNNs with STDP.

\section{FL Architectures}
\label{sec:algorithms}

In this section, we first present the data partitioning schemes across clients, followed by a description of the basic FL architecture which adopts the baseline configurations along the design axes, e.g., centralized, synchronous, homogeneous, and horizontal. We then introduce the hierarchical, heterogeneous, asynchronous, and vertical configurations, considering the baseline configurations for the remaining design axes in each case, without loss of generality.

\subsection{Data Distribution: IID vs Non-IID}
\label{subsec:data-partitioning}

For the horizontal FL configurations, samples are distributed across clients using either IID or non-IID partitioning.

\subsubsection{IID partitioning}
\label{subsec:iid}

For IID data, the available $N_{\mathrm{tr}}$ training samples are randomly shuffled and partitioned into $N$ approximately equal subsets $\mathcal{D}_i$, $i=1,\cdots,N$, where $N$ denotes the number of clients and the $i$-th client is represented by $C_i$. Each client $C_i$ is assigned the subset $\mathcal{D}_i$. This partitioning results in similar label distributions across clients, such that each local dataset approximates the global data distribution.

\subsubsection{Non-IID Partitioning}
\label{subsec:dirichlet}

To model non-IID client data, we employ a Dirichlet-based label skew partitioning scheme. Let $\mathcal{D}=\{(x_j,y_j)\}_{j=1}^{N_{\mathrm{tr}}}$ denote the full training dataset, where $x_j$ and $y_j$ represent the feature vector and class label of the $j$-th sample, respectively. For each class $k$, $k=1,\cdots, K$, where $K$ is the number of classes, we first collect the set of sample indices belonging to class $k$

\begin{equation}
\mathcal{I}_k = \{j \mid y_j = k\}.
\end{equation}

\noindent Next, the class proportions across clients are sampled from a Dirichlet distribution

\begin{equation}
\vec{p}_{k} \sim \mathrm{Dir}(\alpha \vec{1}_N),
\end{equation}

\noindent where $\vec{p}_{k}=[p_{k1},\cdots,p_{kN}]$, $p_{ki}$ is the $k$-th class proportion of the $i$-th client, $\alpha$ denotes the concentration parameter, and $\vec{1}_N$ is the all-ones vector of length $N$. For each class $k$, the sample indices in $\mathcal{I}_k$ are partitioned according to $\vec{p}_{k}$, such that client $C_i$ receives a fraction $p_{ki}$ of the samples belonging to class $k$. The final local dataset $\mathcal{D}_i$ of each client $C_i$ is obtained by accumulating the assigned samples across all classes. For non-IID partitioning, the size of the local dataset $|\mathcal{D}_i|$ varies between clients.

The randomness induced by the Dirichlet distribution determines the degree of imbalance in the client data distributions. Specifically, the parameter $\alpha$ controls the level of statistical heterogeneity across clients. Smaller values of $\alpha < 1$ produce highly skewed allocations, where a client may receive most samples from a given class, whereas larger values of $\alpha > 1$ yield more balanced allocations that approach the IID setting.

\subsection{Basic FL with baseline configurations}
\label{subsec:basic_fl}

\begin{figure}[htbp]
  \centering
  \includegraphics[width=0.8\linewidth]{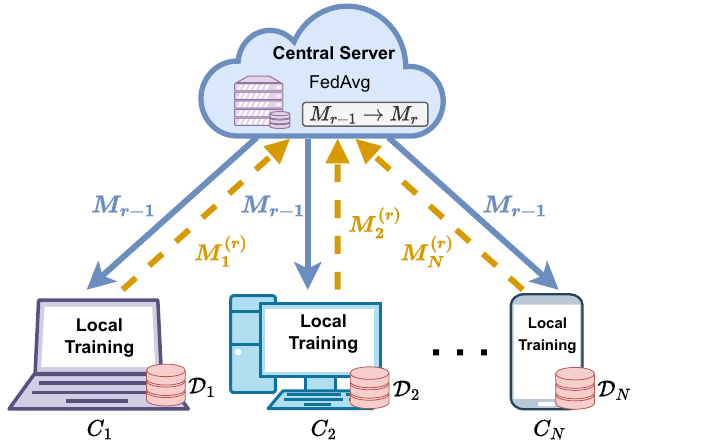}
  \caption{Basic FL architecture.}
  \label{fig:sync}
\end{figure}

The basic FL employs a centralized configuration with a single central server and a set of $N$ clients denoted by $\mathcal{C}=\{C_1,\dots,C_N\}$, as illustrated in Fig.~\ref{fig:sync}. Clients do not communicate with each other. All communication occurs only between clients and the server synchronously via model parameter (e.g., synaptic weight) updates. The architecture further assumes homogeneous clients, meaning that they use the same SNN training framework, training algorithm, and model, as well as horizontal feature partitioning, where each client maintains a private local dataset $\mathcal{D}_i$ containing samples with the same feature space.

Training proceeds over $R$ communication rounds, indexed by $r=1,\dots,R$. Initially, the server randomly initializes the global model parameters, denoted by $M_0$. At the end of each communication round $r$, the server holds the updated global model parameters $M_r$.

Each communication round $r$ consists of the following steps:
\begin{enumerate}
    \item \emph{Client sampling and broadcast}:
    The server samples $P_r$ of the $N$ clients to participate in round $r$. We denote the participant set by $\mathcal{P}^{(r)} \subseteq \mathcal{C}$, $P_r=|\mathcal{P}^{(r)}|$. The server then broadcasts the current global parameters $M_{r-1}$ to each participating client.

    \item \emph{Local training}:
    Each client $C_i$ initializes its local SNN with $M_{r-1}$ and trains on its private dataset $\mathcal{D}_i$ for $E$ local epochs. After training is completed in round $r$, client $C_i$ obtains updated parameters $M_i^{(r)}$ and transmits either $M_i^{(r)}$ or the delta update 
    
    \begin{equation}\label{eq:delta_update}
        \Delta M_i^{(r)} = M_i^{(r)} - M_{r-1}, 
    \end{equation}
    
    \noindent to the server, reporting also its local sample count $|\mathcal{D}_i|$. 

    \item \emph{Server aggregation (FedAvg)}:
    The server aggregates the client updates through a weighted averaging scheme to obtain the updated global model $M_{r}$. We employ the standard FedAvg aggregation method, which can be expressed differently depending on whether clients transmit full model parameters or delta updates.

For full model parameter updates, the aggregation is given by
\begin{equation}\label{Eq:Mr+1_v1}
    M_{r} =
    \frac{1}{\sum_{i \in \mathcal{P}^{(r)}} |\mathcal{D}_i|}
    \sum_{i \in \mathcal{P}^{(r)}} |\mathcal{D}_i|\, M_i^{(r)},
\end{equation}
\noindent whereas for delta updates, it becomes
\begin{equation}\label{Eq:Mr+1_v2}
    M_{r} =
    M_{r-1} +
    \frac{1}{\sum_{i \in \mathcal{P}^{(r)}} |\mathcal{D}_i|}
    \sum_{i \in \mathcal{P}^{(r)}} |\mathcal{D}_i|\, \Delta M_i^{(r)}.
\end{equation}
\noindent In both cases, each client contribution is weighted according to the size of its local dataset relative to the total amount of data held by all participating clients in round $r$.

    \item \emph{Evaluation}:
    After aggregation, the server evaluates $M_{r}$ on a centralized held-out test set and logs global accuracy and loss for round $r$.
\end{enumerate}

The final global model is $M_{R}$.

\subsection{Hierarchical FL}
\label{subsec:hfl}

\begin{figure}[htbp]
  \centering
  \includegraphics[width=1.08\linewidth]{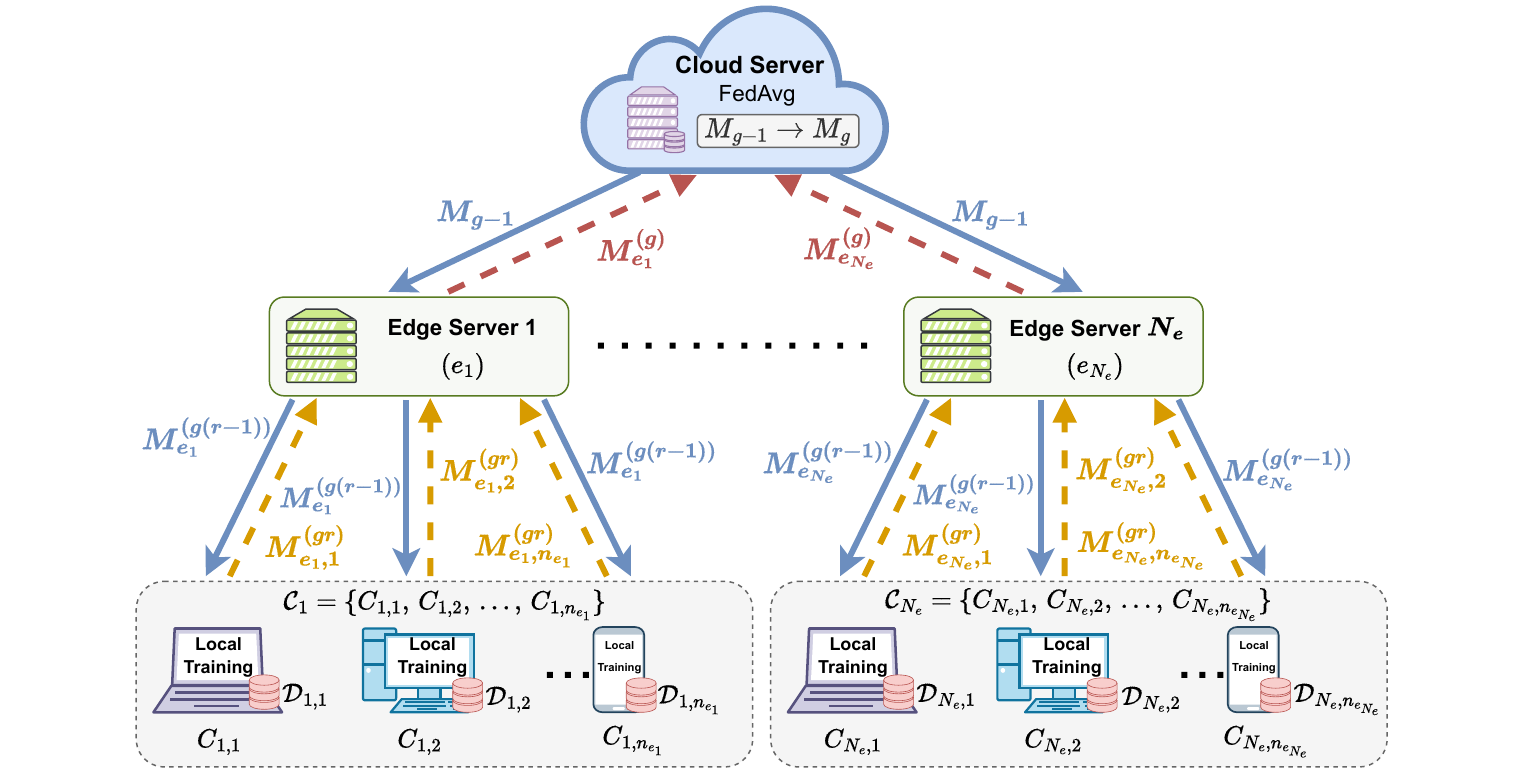}
  \caption{Hierarchical FL architecture.}
  \label{fig:hfl}
\end{figure}

To reduce communication latency and mitigate the adverse effects of non-IID data, a three-tier \emph{client--edge--cloud} hierarchical FL protocol can be used. In contrast to centralized FL, where all clients connect directly to a single cloud server, hierarchical FL introduces intermediate edge servers that first aggregate client updates locally before transmitting edge-level models to the cloud. This reduces the frequency of long-range communication and allows partial consensus to be reached within each edge group before global model aggregation.

Let $\mathcal{E}=\{e_1,\dots,e_{N_e}\}$ denote the set of edge servers, where $e_i$ represents the $i$-th edge server and $N_e$ denotes the total number of edge servers. Each edge server $e_i$ is assigned a disjoint subset of clients, denoted by $\mathcal{C}_i$, such that
\begin{equation}
\bigcup_{i=1}^{N_e} \mathcal{C}_i = \mathcal{C},
\quad
\mathcal{C}_i \cap \mathcal{C}_j = \emptyset,
\quad \forall i \neq j.
\end{equation}
\noindent Let $\mathcal{C}_i=\{C_{i,1},\ldots,C_{i,n_{e_i}}\}$ denote the set of clients assigned to edge server $e_i$, where $n_{e_i}$ is the number of clients, e.g., $|\mathcal{C}_i|=n_{e_i}$. The $j$-th client is denoted by $C_{i,j}$, and its local dataset is denoted by $\mathcal{D}_{i,j}$.

Let $M_g$ and $M_{e_i}^{(g)}$ denote the cloud global model and the local model maintained by edge server $e_i$, respectively, at the end of global round $g$, where $g=1,\dots,R_g$ and $R_g$ denotes the total number of global rounds. At the beginning of each global round $g$, the cloud broadcasts the global model $M_{g-1}$ to all edge servers, which use it to initialize their respective local models. Subsequently, before the next cloud-level aggregation, each edge server performs $R_e$ rounds of edge-local aggregation following a procedure analogous to steps~1--3 of the basic FL (see Section~\ref{subsec:basic_fl}). Specifically, let $M_{e_i}^{(gr)}$ denote the local model maintained by edge server $e_i$ at the end of local round $r$ within global round $g$. At each local round $r$, edge server $e_i$ selects a fraction $\rho_i$ of its assigned clients for participation, ensuring that at least one client is selected. Without loss of generality, we assume the same participation fraction across all edge servers, i.e., $\rho_i=\rho\,\, \forall i$. Let $\mathcal{P}_i^{(gr)} \subseteq \mathcal{C}_i$ denote the subset of participating clients. Its cardinality is given by $|\mathcal{P}_i^{(gr)}| =
\max\left(1,\left\lfloor \rho_i\cdot n_{e_i} \right\rfloor\right)$. The edge model $M_{e_i}^{(g(r-1))}$ at the beginning of round $r$ is then broadcast to all participating clients. Each selected client trains locally on its private data and returns its update to the edge server, where $M_{{e_i},j}^{(gr)}$ denotes the model update from the $j$-th client linked to server $e_i$ in round $r$ within global round $g$. The edge aggregates the received client models using sample-weighted FedAvg as in Eqs. (\ref{Eq:Mr+1_v1})--(\ref{Eq:Mr+1_v2}), yielding an updated edge model $M_{e_i}^{(gr)}$. Repeating this process for several edge-local rounds produces the final edge model for the current global round $M_{e_i}^{(g)}$. Thereafter, each edge server sends its trained model to the cloud. Each edge upload is weighted by the total dataset size available to the edge's client group
\begin{equation}
\left|\mathcal{D}_{e_i}\right|
= \sum_{j=1}^{n_{e_i}}\left|\mathcal{D}_{i,j}\right|.
\end{equation}
\noindent This is a static quantity determined by the client-to-edge assignment and does not depend on how many clients actually participated during the edge-local rounds. 
Finally, the cloud performs a sample-weighted FedAvg across the received edge updates to obtain the global model at the end of round $g$. For example, considering full model parameter updates, the global model is
\begin{equation}
M_{g}=\frac{1}{\sum_{i=1}^{N_e}\left|\mathcal{D}_{e_i}\right|}\sum_{i=1}^{N_e}\left|\mathcal{D}_{e_i}\right|M_{e_i}^{(g)}.
\end{equation}

\noindent The resulting global model $M_g$ is then broadcast to all edge servers to initialize the next global round.

Hierarchical FL trades communication between the cloud and individual clients for communication within edge groups. Let $|M|$ denote the number of model parameters, corresponding to the size of a single download or upload, whether full model parameters or delta updates are transmitted. In basic FL, the total communication volume, measured in model  exchanges, is $2PR|M|$, accounting for one download and one upload per client in each round. In hierarchical FL, the cloud-edge communication amounts to $2N_eR_g|M|$, while each global round incurs an additional $2N_eP_eR_e|M|$ for edge-client communication, assuming an equal number $P_e$ of participating clients per edge server. Consequently, the total communication volume in hierarchical FL is $2N_eR_g|M|+2N_eP_eR_e|M|R_g
=2N_e(1+R_eP_e)R_g|M|$.

The number of model updates is $R_gN_eP_eR_e$ for hierarchical FL compared with $RP$ for basic FL.

\subsection{Heterogeneous FL}
\label{subsec:hetero}

In more realistic scenarios, clients are heterogeneous and may differ in their resource configurations. Such heterogeneity can arise from the use of different SNN training frameworks, different SNN training algorithms, different configurations of the same training algorithm (e.g., different optimization hyperparameters, loss functions, or surrogate-gradient functions), different hardware platforms for training (e.g., GPUs or neuromorphic processors), different instances of the same hardware type (e.g., different GPU models), and varying levels of hardware availability or utilization when computational resources are shared among multiple concurrent tasks.

\textit{Spike-FL} supports four heterogeneous modes:

\begin{enumerate}
    \item \emph{SNN training framework heterogeneity}: Clients train an identical SNN architecture using different SNN training frameworks. The primary challenge is ensuring compatibility of the model weights exchanged between the server and clients. In particular, different SNN training frameworks may adopt different layer and weight naming conventions, as well as different tensor layouts for operations such as convolution. To address this issue, \textit{Spike-FL} assumes that the cloud server operates according to SNN training framework $A$. When a client uses a different SNN training framework $B$, \textit{Spike-FL}  applies bidirectional transformations, $\mathcal{T}_{\mathrm{A}\rightarrow\mathrm{B}}$ and $\mathcal{T}_{\mathrm{B}\rightarrow\mathrm{A}}$, to the server-to-client and client-to-server model updates, respectively. These transformations perform only parameter renaming and tensor reshaping, preserving the numerical values of the model weights. Consequently, semantically equivalent model weight updates can be exchanged transparently across heterogeneous clients. The neuron model, neuron-specific parameters (e.g., membrane time constant, firing threshold, reset potential, leakage, refractory period), surrogate gradient function, and other training hyperparameters may differ across clients and remain local. 

    \item \emph{SNN training algorithm heterogeneity}: Clients train an identical SNN architecture using different SNN training algorithms. For clients employing ANN-to-SNN conversion, the framework supports two operating modes:

\begin{enumerate}
    \item \emph{ANN-domain aggregation}: Clients train an ANN locally and transmit the ANN weights to the server after each communication round. ANN-to-SNN conversion is performed only after the final FL round. Experimental results indicate that ANN weights generally have larger magnitudes, which can introduce bias during model aggregation. To mitigate this effect, ANN weight updates are scaled by a factor proportional to $1/T$ before being uploaded to the server, where $T$ denotes the number of timesteps in the inference window. 

    \item \emph{SNN-domain aggregation}: Clients perform ANN-to-SNN conversion at the end of every communication round and transmit the resulting SNN weights to the server. 
\end{enumerate} 
In both operating modes, ANN clients resume local training using the aggregated global weights. No inverse scaling is applied in ANN-domain aggregation.

\item \emph{SNN model heterogeneity}: 
FedAvg cannot directly aggregate models with different topologies, e.g., different numbers of layers or feature maps/neurons per layer. Heterogeneity in SNN training frameworks assumes that clients share the same SNN topology but may employ different neuron models and dynamics, thereby resulting in different SNN models. As we will see in Section~\ref{subsec:vertical-fl}, vertical FL relies on a different aggregation mechanism and can accommodate clients with different SNN topologies. 

\item \emph{Hardware platform heterogeneity}: When clients use different hardware platforms or have varying levels of resource availability, the amount of local training completed during each communication round may differ across clients. This scenario is addressed by the asynchronous FL architecture described in Section \ref{subsec:async-fl}.
    
\end{enumerate}

\subsection{Asynchronous FL}
\label{subsec:async-fl}

\begin{figure}[htbp]
  \centering
  \includegraphics[width=1.0\linewidth]{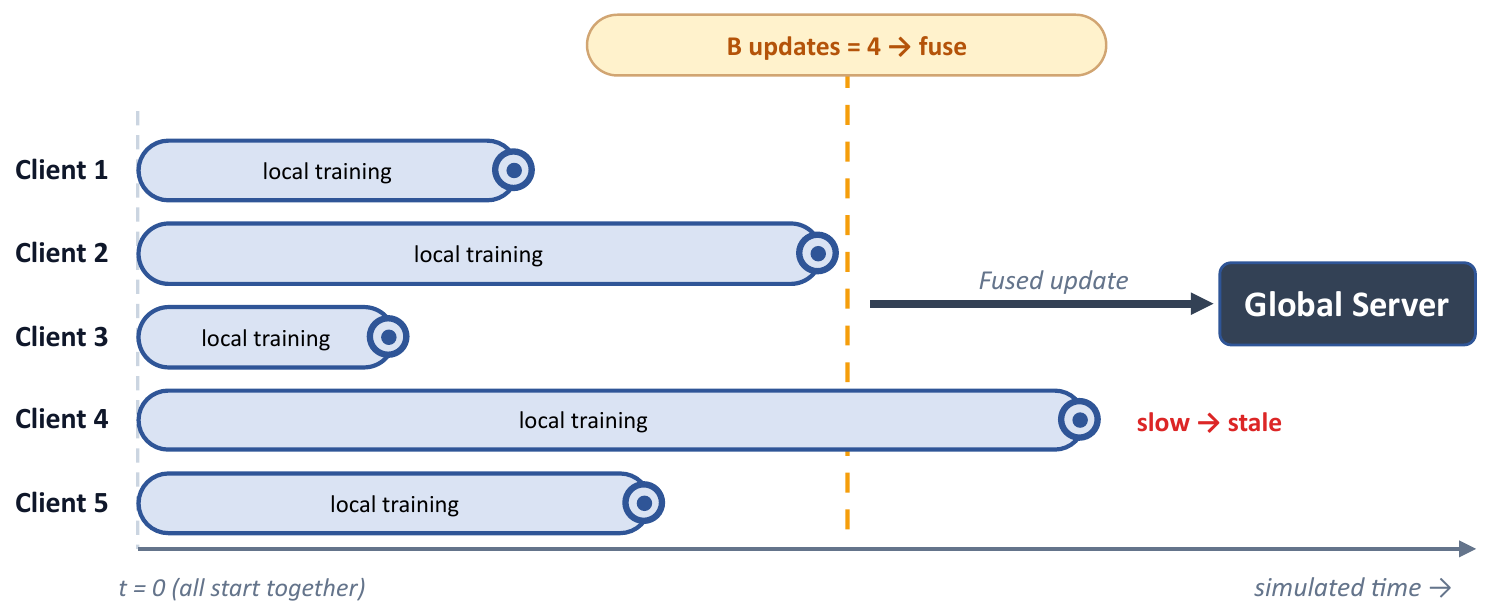}
  \caption{Asynchronous FL architecture illustrated for $B=4$.}
  \label{fig:async}
\end{figure}

In the case of heterogeneous clients, local training durations vary across participants. Combined with heterogeneous communication delays between clients and the server, learning interruptions, model transmission failures, etc., these variations result in model updates arriving at the server asynchronously, as illustrated in Fig. \ref{fig:async}.

Without loss of generality, we present asynchronous FL in the context of centralized, horizontal FL. The same underlying principle extends to the other FL configurations. Furthermore, we do not assume any particular source of client heterogeneity.

To model asynchronous behavior, a random duration $T_{tr}^i$ is drawn each time client $C_i$ starts a local training task, i.e., each time it receives a global model. This duration accounts for both local model training and the subsequent upload of the model update to the server. Durations are thus drawn per training task, not once per client and not at the start of every round: a client whose task is still in progress when a round ends keeps its duration, so its task can span several rounds. Asynchronous FL proceeds over $R$ global rounds, indexed by $r=1,\ldots,R$, as follows:

\begin{enumerate}

\item \textit{Initialization}: At the beginning, all clients receive the randomly initialized global model $M_0$ and start local training, each with its own duration $T_{tr}^i$. In contrast to synchronous FL, no client sampling is performed, thus there is no participant variable $P$.

\item \textit{Local training}: Clients train simultaneously locally on their private datasets $\mathcal{D}_i$ at their own speed. When a client finishes training, it sends its locally updated model to the cloud server. The client then waits until the next global round before resuming training.

\item \textit{Server aggregation}: The server collects client updates as they arrive and initiates aggregation once it has received $B$ uploads, where $B$ denotes the number of client updates accumulated before processing them as a group. The received updates are then incorporated sequentially according to their arrival order to construct the next global model. Let $\{C'_i\}_{i=1}^{B}$ denote the ordered set of clients whose updates participate in the aggregation. Furthermore, let $M_i^{(r)}(t_i^{(r)})$ denote the model update received from the $i$-th client in this ordered set, where $t_i^{(r)}$ is the time at which the update reaches the server. 
The updates are ordered such that $t_i^{(r)} \leq t_j^{(r)}$, $\forall i<j$. The global model is updated recursively as follows
\begin{equation}
\label{Eq:model_updates_AFL}
\begin{aligned}
M_{r}(t_i^{(r)})
&= \left(1-\lambda(t_i^{(r)})\right)
   M_{r}(t_{i-1}^{(r)}) \\
&\quad + \lambda(t_i^{(r)})
   M_i^{(r)}(t_i^{(r)}),
\end{aligned}
\end{equation}
\noindent for $i=1,\ldots,B$, where $\lambda(t_i^{(r)})$ denotes the utility coefficient associated with the update received from the $i$-th client at time $t_i^{(r)}$. This coefficient determines the contribution of the client update to the global model. Specifically, larger values of $\lambda(t_i^{(r)})$ assign greater weight to the incoming client model, whereas smaller values place more emphasis on the current global model. The definition of the utility function is presented in detail in Section~\ref{subsubsec:utility_AFL}. In Eq. (\ref{Eq:model_updates_AFL}), the aggregation process is initialized at each round using the final global model obtained in the previous round

\begin{equation}
M_{r}(t_{0}^{(r)}) = M_{r-1}(t_{B}^{(r-1)})=M_{r-1}, \quad r \geq 1.
\end{equation}

Consequently, the global model evolves continuously across rounds, incorporating client updates sequentially in the order in which they are received by the server.

\item \textit{Broadcast to clients}: At the conclusion of round $r$, the global model is given by $M_{r} = M_{r}(t_{B}^{(r)})$. The server then broadcasts this updated model only to the $B$ clients whose updates were incorporated during the aggregation process. These clients start a new local training task, each with a newly drawn duration $T_{tr}^i$. Clients whose tasks are still in progress do not receive the updated model; they continue their tasks with the durations drawn when the tasks started.

\end{enumerate}


\subsubsection{Utility Function}\label{subsubsec:utility_AFL}

The utility function is defined as

\begin{equation}\label{eq:utility_function_async}
\lambda(t_i^{(r)})
=
\gamma \cdot \psi_i \cdot \beta(t_i^{(r)}) \cdot \zeta(t_i^{(r)}),
\end{equation}

\noindent where $\gamma$ is a scaling constant that controls the maximum influence of a client update on the global model, $\psi_i$ is the sample-ratio factor, $\beta(t_i^{(r)})$ is the staleness factor, and $\zeta(t_i^{(r)})$ is the spike-rate factor. The individual factors of the utility function are described in detail below. While $\gamma$ and $\psi_i$ remain constant throughout training, $\beta(t_i^{(r)})$ depends on communication latency and model freshness, whereas $\zeta(t_i^{(r)})$ depends on local training dynamics. To keep the aggregation a convex combination, the utility coefficient is clamped to $\lambda(t_i^{(r)}) \in [0,1]$.

\paragraph{Sample-ratio factor}
The sample-ratio factor $\psi_i$ is defined as the relative dataset size of client $i$

\begin{equation}
\label{Eq:psi}
\psi_i
=
\frac{|\mathcal{D}_i|}
{\sum_{j=1}^{N} |\mathcal{D}_j|},
\end{equation}

\noindent and assigns greater weight to clients with larger local datasets. This reflects the intuition that updates derived from more training samples should contribute more strongly to the global model.

\paragraph{Staleness factor} 

The staleness factor $\beta(t_i^{(r)})$ quantifies how outdated a client update is relative to the current state of the global model. Because the server does not wait for all clients to finish training, faster clients contribute more frequently, while slower clients may send updates trained on an older version of the global model. Consequently, updates generated from older model versions may be less informative and should have a reduced impact on aggregation. To capture this effect, staleness is measured as

\begin{equation}
s_i^{(r)} = t_i^{(r)} - t_{i}^{\mathrm{send}},
\end{equation}

\noindent where $t_{i}^{\mathrm{send}}$ denotes the time at which client $i$ received the global model last time and used it for its local training, and $t_i^{(r)}$ denotes the time at which the corresponding model update is received by the server, $t_i^{(r)}>t_{i}^{\mathrm{send}}$. Larger values of $s_i^{(r)}$ indicate that the update was generated from an increasingly outdated model and therefore should receive less weight during aggregation. The staleness factor is then computed as

\begin{equation}
\label{Eq:staleness}
\beta(t_i^{(r)})
=
\frac{1}{1+\exp(s_i^{(r)})}.
\end{equation}

\noindent This sigmoid-based formulation monotonically decreases with increasing staleness, thereby reducing the contribution of delayed updates to the global model.

\paragraph{Spike-rate factor} 

The spike-rate factor $\zeta(t_i^{(r)})$ reflects how the client's average neuron firing rate $\mathrm{SR}_i^{(r)}$ compares to its historical average. A client 
whose neurons fire at an unusual rate likely produces a lower-quality update, so its contribution is down-weighted. 

The average neuron firing rate of client $i$ during round $r$, denoted by $\mathrm{SR}_i^{(r)}$, is defined as the mean number of spikes emitted per neuron per timestep over the entire local training process. It is calculated as

\begin{equation}
\mathrm{SR}_i^{(r)}
=
\frac{\text{total spikes}}
{\text{total neurons} \times T}.
\end{equation}

\noindent where total neurons counts every spiking neuron once for each training sample presented during local training.

Whenever a client transmits a model update to the server, it also reports its average neuron firing rate $\mathrm{SR}_i^{(r)}$. The server records the median of the $B$ firing rates received in round $r$ in the firing-rate history of each participating client. To compute the spike-rate factor $\zeta(t_i^{(r)})$ for a given client update, the server first estimates the mean $\mu_i^{(r)}$ and standard deviation $\sigma_i^{(r)}$ from the client's historical firing-rate records. The spike-rate factor is then computed as
\begin{equation}
\label{Eq:zeta}
\zeta(t_i^{(r)})
=
\frac{1}{\sqrt{2\pi}\,\sigma_i^{(r)}}
\exp\!\left(
-\frac{\left(\mathrm{SR}_i^{(r)}-\mu_i^{(r)}\right)^2}
     {2\left(\sigma_i^{(r)}\right)^2}
\right),
\end{equation}
\noindent which corresponds to the value of a Gaussian distribution centered at the mean of the median firing rates recorded for that client. As a result, each client's update is evaluated relative to an adaptive, history-based reference rather than against a fixed global reference.

When fewer than two historical firing-rate observations are available, reliable estimates of $\mu_i^{(r)}$ and $\sigma_i^{(r)}$ cannot be obtained. In such cases, a neutral prior is adopted by setting $\zeta(t_i^{(r)}) = 1$, allowing the utility function to depend solely on the sample-ratio and staleness factors, $\psi_i$ and $\beta(t_i^{(r)})$, until sufficient historical data have been accumulated. Once at least two observations are available, the spike-rate factor is computed according to Eq. (\ref{Eq:zeta}).

\subsection{Vertical FL}
\label{subsec:vertical-fl}

\newcommand{\vflpanel}[1]{%
  \makebox[\linewidth][c]{%
    \hspace*{4mm}%
    \includegraphics[width=0.9\linewidth]{#1}%
    \hspace*{-4mm}%
  }%
}

\begin{figure}[t]
  \centering
  \begin{subfigure}{\linewidth}
    \centering
    \vflpanel{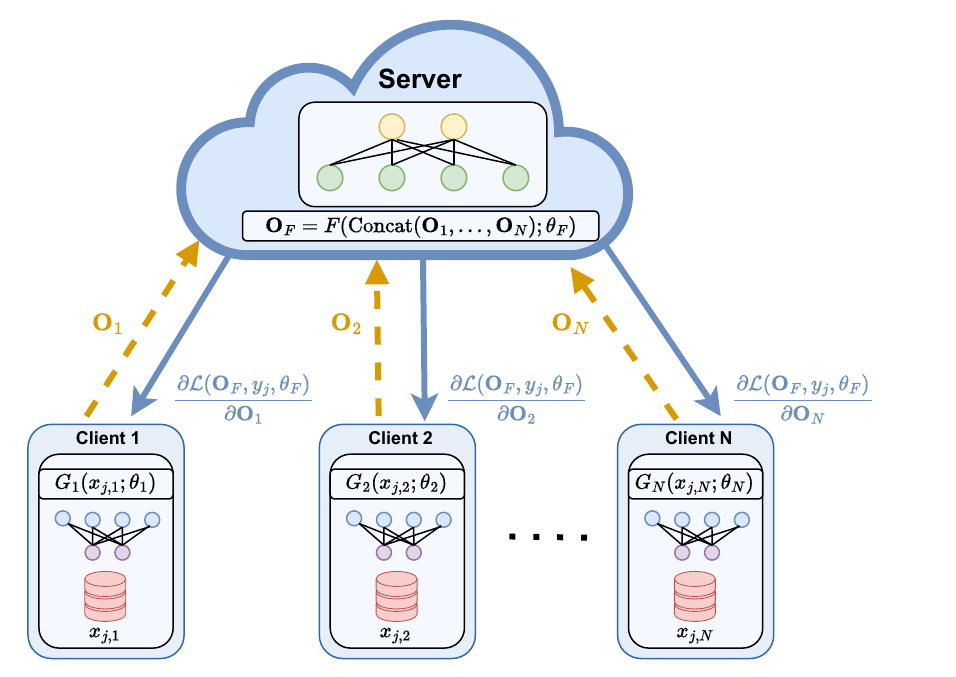}
    \caption{Vertical FL with split mode.}
    \label{fig:vfl-split}
  \end{subfigure}

  \vspace{0.6em}
  \begin{subfigure}{\linewidth}
    \centering
    \vflpanel{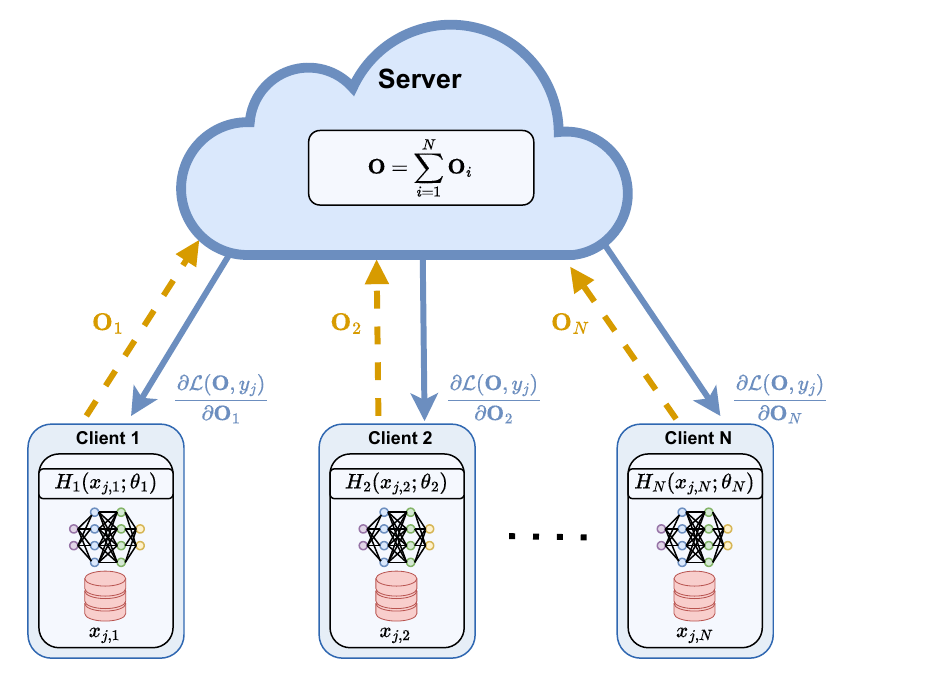}
    \caption{Vertical FL with no-split mode.}
    \label{fig:vfl-nosplit}
  \end{subfigure}
  \caption{Vertical FL architectures.}\vspace{-0.6cm}
  \label{fig:vfl-modes}
\end{figure}

Vertical FL addresses the scenario where clients hold distinct subsets of features corresponding to the same set of input samples, while the server has access to the associated labels of the samples. In general, the input of the SNN is represented as a binary spatio-temporal tensor:

\begin{equation}\label{eq:input_tensor}
   \mathbf{x} \in \{0,1\}^{C\times H\times W\times T}, 
\end{equation}

\noindent where $C$ is the number of input channels (e.g.,\ $C\!=\!2$ in the case of a DVS with on/off
polarities), $H\!\times\! W$ is the spatial
resolution, and $T$ is the number of timesteps. Without loss of generality, we assume that the feature partitioning is performed along the width dimension $W$. Consequently, each client is assigned a vertical slice of the input tensor. The number of clients $N$ is predefined by the user. The first $N-1$ clients are assigned $W_i=\left\lfloor W/N \right\rfloor$ features, $i=1,\cdots,N-1$, where $W_i$ denotes the number of features assigned to the $i$-th client, while the remaining features are allocated to the last client, e.g., $W_N=\left\lfloor W/N \right\rfloor+(W \bmod N)$. Let $\mathbf{x}_{j,i} \in
    \{0,1\}^{C\times H\times W_i\times T}$ denote the sub-tensor corresponding to the $j$-th sample in the dataset assigned to the $i$-th client, where the widths satisfy $\sum_{i=1}^{N} W_i = W$.

Note that data partitioning does not apply in the case of vertical FL. Moreover, all clients participate in every round, thus there is no participant variable $P$.

We consider two different training modes:

\begin{enumerate}
    \item \emph{Split mode}: The model is split at an intermediate ``cut" layer, resulting in a top model $F$ deployed on the server and multiple bottom models $G_i$, one for each client $i$, as illustrated in Fig. \ref{fig:vfl-split}. The weights of the top model are denoted by $\theta_F$, while the weights of the $i$-th bottom model are denoted by $\theta_i$. During each training iteration, client $i$ performs a forward pass using its local input and transmits its spiking output $\mathbf{O}_i=G_i(\mathbf{x}_{j,i};\theta_i)$ to the server. The server concatenates the received outputs $\mathbf{O}_i$ at each timestep and uses the resulting representation as the input to the top model to compute the final prediction

\begin{equation}
\scriptsize
\begin{aligned}
\mathbf{O}_F &=  F\left(\operatorname{Concat}\left(
    G_1(\mathbf{x}_{j,1};\theta_1),\cdots,
    G_N(\mathbf{x}_{j,N};\theta_N)\right);\theta_F\right) \\
    &= F\left(\operatorname{Concat}(\mathbf{O}_1,\cdots,\mathbf{O}_N);\theta_F\right).
\end{aligned}
\end{equation}

    Subsequently, the server evaluates the loss gradients $\frac{\partial \mathcal{L} (\mathbf{O}_F,y_j,\theta_F)}{\partial \theta_F}$ and $\frac{\partial \mathcal{L}(\mathbf{O}_F,y_j,\theta_F)}{\partial \mathbf{O}_i}$, where $y_j$ denotes the label of input $\mathbf{x}_j$. The top model parameters $\theta_F$ are updated through backpropagation, and the gradients $\frac{\partial \mathcal{L}(\mathbf{O}_F,y_j,\theta_F)}{\partial \mathbf{O}_i}$ are transmitted back to the corresponding clients. Each client then updates its local model parameters $\theta_i$ through back-propagation.

    \item \emph{No-split mode}: Each client maintains its own complete model $H_i$, and the server does not contain a trainable top model, as illustrated in Fig. \ref{fig:vfl-nosplit}. The parameters of the $i$-th client model are denoted by $\theta_i$. During each training iteration, client $i$ applies its local input $\mathbf{x}_{j,i}$ and transmits to the server its spiking output
    \begin{equation}
    \mathbf{O}_i = H_i(\mathbf{x}_{j,i};\theta_i) \in \{0,1\}^{K \times T},
    \end{equation}
    \noindent for $i = 1,\dots,N$, where $K$ is the number of output neurons, one for each class, $T$ is the number of timesteps, 1 denotes spike, and 0 no spike. Let $O_i(k,t)\in \{0,1\}$ denote the response of output neuron $k$ at timestep $t$ of the model of client $i$, $k=1,\cdots,K$. The server receives the outputs $\mathbf{O}_i$ from all clients and aggregates them through summation at each timestep:
    \begin{equation}
    \begin{aligned}
    \mathbf{O} &= \sum_{i=1}^{N} \mathbf{O}_i, \\[2pt]
    O(k,t) &= \sum_{i=1}^{N} O_i(k,t) \;\in\; \{0,1,\dots,N\},
    \end{aligned}
    \end{equation}
    Thus, if multiple clients spike for the same class $k$ at the same timestep $t$, their spikes are counted in $O(k,t)$. The aggregated output is therefore a spike-count tensor rather than a binary spike tensor. The predicted label $\hat{y}_j$ is obtained by rate decoding:
    \begin{equation}
    \begin{aligned}
    \hat{y}_j
    &= \operatorname*{arg\,max}_{k \in \{1,\dots,K\}}\ \frac{1}{T}\sum_{t=1}^{T}O(k,t).
    \end{aligned}
    \end{equation}
    The server evaluates the loss gradients $\frac{\partial \mathcal{L}(\mathbf{O},y_j)}{\partial \mathbf{O}_i}$ and transmits them back to the corresponding clients. Each client then updates its local model parameters $\theta_i$ through backpropagation.

\end{enumerate}

Since these vertical FL architectures do not involve parameter aggregation, they can accommodate clients running different SNN models. This enables a third form of SNN model heterogeneity, which is not natively supported by other FL configurations that rely on parameter aggregation and therefore require a common model topology.

\section{FL framework design}
\label{sec:FLframework_overview}

\textit{Spike-FL} supports all possible combinations of FL configurations summarized in Table~\ref{tab:fl_dimensions} and detailed in Section~\ref{sec:algorithms}. Starting from the basic FL configuration, users can independently replace the centralized single-cloud server topology with a hierarchical cloud-edge-client topology, synchronous client operation with asynchronous operation, homogeneous clients with heterogeneous clients, and horizontal with vertical feature partitioning, or combine such configurations to construct more complex FL architectures. 

\begin{figure*}[t]
  \centering
  \includegraphics[width=1\linewidth]{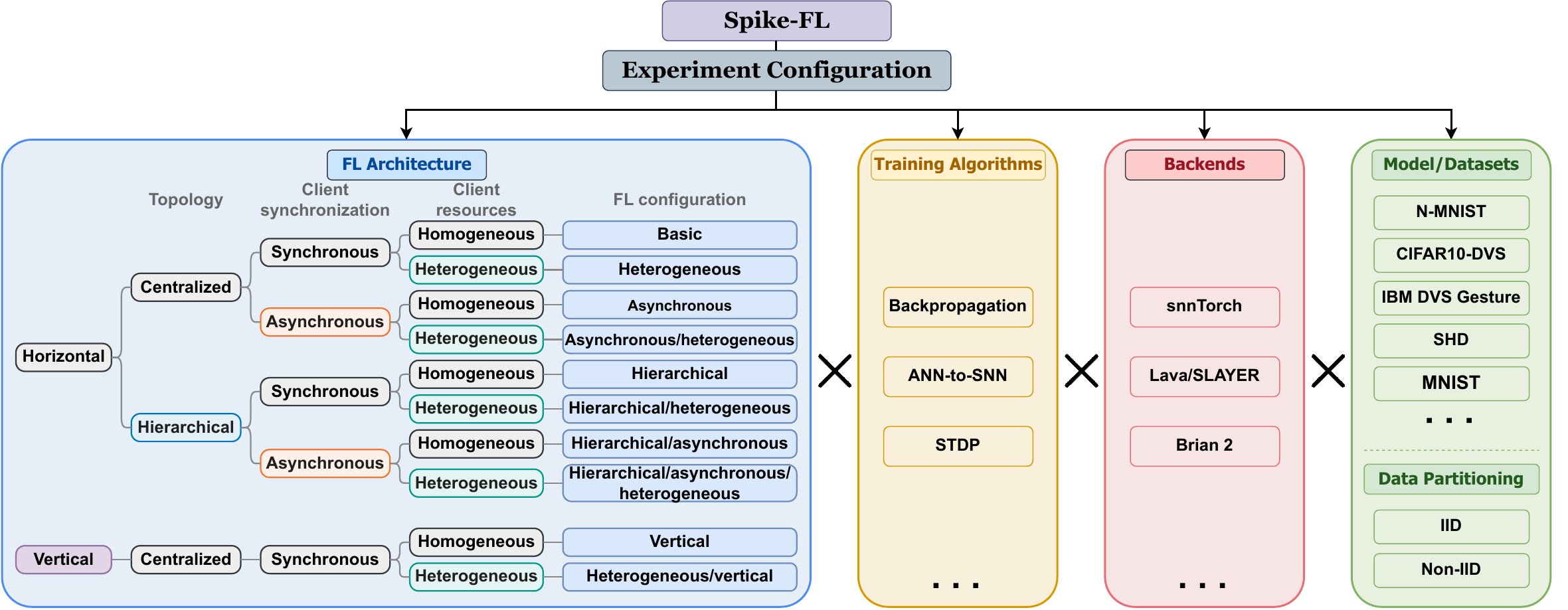}
  \caption{Configuration options in \textit{Spike-FL}.}\vspace{-0.5cm}
  \label{fig:case}
\end{figure*}

The configuration options are summarized in Fig.~\ref{fig:case}. Each experiment is characterized by five independent choices: the FL architecture, the SNN training algorithm, the SNN training software backend, the SNN model/dataset, and the data partitioning strategy, e.g., IID or non-IID. 

In its current version, \textit{Spike-FL} integrates three widely used SNN training frameworks for local client training: snnTorch, Lava/SLAYER, and Brian 2. It also supports the three main SNN training approaches: backpropagation, ANN-to-SNN conversion, and STDP. Backpropagation is implemented through snnTorch and Lava/SLAYER, each employing its own adaptation of the algorithm. For the conversion from ANN-to-SNN, we implement the QCFS~\cite{bu2022optimal} and Sinabs~\cite{sinabs} methods, without invoking any of the three SNN training frameworks. STDP is supported through Brian 2.

The GitHub repository provides a collection of SNN models trained on various datasets, i.e., MNIST, N-MNIST, IBM DVS Gesture, CIFAR10-DVS and SHD. These models and datasets are described in more detail in Section~\ref{sec:case_studies}. The repository includes pre-trained versions of these models using different training algorithms, achieving state-of-the-art accuracy, serving as reference baselines for assessing the accuracy of FL against centralized learning on a single client.

An FL experiment can be launched with a single command-line instruction comprising a set of flags summarized in Table~\ref{tab:flags}. The flags specify the FL architecture and configure its associated parameters, following the parameterization introduced in Section~ \ref{sec:algorithms}. For each flag, Table~\ref{tab:flags} provides a description, the corresponding parameter symbol (when applicable) as defined in Section~\ref{sec:algorithms}, and the default parameter value.

The first group of flags is common to all FL experiments with few exceptions listed in the footnote of Table~\ref{tab:flags}. It specifies the SNN model(s), dataset, data partitioning strategy, standard FL parameters (i.e., number of clients, global communication rounds, and local training epochs), random seed, model update mode (i.e., full parameters or delta updates), learning hyperparameters (e.g., learning rate and weight decay), etc. The plural form ``models" accounts for heterogeneous FL, where clients may use one of two different SNN backends or training algorithms, with a separate model defined for each client group. It also covers vertical FL, which supports heterogeneity in model topology and, in split mode, allows the model to be partitioned between clients and the server.

The second group of flags determines the SNN backend and training method in the case of homogeneous clients, with the defaults being snnTorch and backpropagation. It also sets backend-specific parameters.

The third group of flags corresponds to client-level centralized learning, where there is no server and each client trains its own model using only its local dataset. This mode serves as a baseline for evaluating the benefits of collaborative FL.

The next flags configure the FL architecture, with basic FL as the default. Each FL architecture has a dedicated set of flags for specifying its corresponding parameters. For heterogeneous FL, SNN backend and training algorithm heterogeneity is specified with $\texttt{--hetero}$ and $\texttt{--hetero2}$, respectively. Combinations of FL configurations are specified by combining their flags, e.g., \texttt{--hfl} \texttt{--async} for hierarchical/asynchronous FL and $\texttt{--vfl\_split}$ $\texttt{--hetero}$ for heterogeneous/vertical FL with split mode and SNN backend heterogeneity. 
 
The last group of flags provides auxiliary options, such as evaluating a saved model, limiting the size of the original training set, and skipping client model evaluation.

Table~\ref{tab:commands} lists example command lines for all experiments presented in Section \ref{sec:results}. Each row corresponds to an FL experiment and specifies the relevant subsection, FL architecture, and corresponding command line.

With a single command line, \textit{Spike-FL} prepares the SNN and dataset and executes client training, model aggregation, and evaluation, without requiring any source-code modifications. Upon completion, it saves the trained model parameters and exports training and evaluation results to CSV files. These results include, for example, global model accuracy and loss across federated rounds, communication volumes between the server and clients (and between edge servers and clients in hierarchical FL), and, in asynchronous FL, the utility function and its constituent factors for each client update.

The same experiment can be repeated to assess model accuracy under different data partitioning strategies, by varying $\alpha$ for non-IID data partitioning, as well as by varying the total number of clients $N$ and the number of clients $P$ participating in each round (if applicable).

\begin{table*}[!t]
\centering
\caption{Command-line flags in \textit{Spike-FL}.}
\label{tab:flags}
\scriptsize
\setlength{\tabcolsep}{2.5pt}
\renewcommand{\arraystretch}{1.0}
\begin{minipage}[t]{0.495\textwidth}
\begin{tabular*}{\linewidth}[t]{@{\extracolsep{\fill}}>{\ttfamily}l l l >{\raggedright\arraybackslash}p{3.3cm}@{}}
\toprule
\textrm{\textbf{Flag}} & \textbf{Symbol} & \textbf{Default} & \textbf{Description} \\
\midrule
\multicolumn{4}{@{}l}{\textit{Common}$^{\dagger}$} \\
--model & -- & -- & SNN model(s) definition \\
--dataset & $\mathcal{D}$ & required & Dataset: \texttt{nmnist}, \texttt{gesture}, \texttt{cifar10dvs}, \texttt{shd}, \texttt{mnist} \\
--num\_clients & $N$ & 10 & Number of clients \\
--global\_rounds & $R$, $R_g$ & 100 & Number of global rounds \\
--local\_epochs & $E$ & 5 & Number of local epochs\\
--iid & -- & True & IID data partitioning \\
--non\_iid & -- & False & non-IID data partitioning \\
--dirichlet\_alpha & $\alpha$ & 0.5 & Dirichlet concentration \\
--timesteps & $T$ & 16 & Number of timesteps \\
--batch\_size & -- & 32 & Mini-batch size \\
--seed & -- & 42 & Random seed \\
--no\_delta & -- & False & Send $M_i^{(r)}$ instead of $\Delta M_i^{(r)}$ \\
--lr & -- & Table~\ref{tab:snn_parameters} & Learning rate\\
--weight\_decay & -- & Table~\ref{tab:snn_parameters} & Weight decay \\
\addlinespace[1.5pt]
\multicolumn{4}{@{}l}{\textit{Backend and training method (homogeneous FL)}} \\
--lava & -- & False & Lava/SLAYER clients; if False, then automatically snnTorch are selected \\
--lava\_defaults & -- & False & 8-bit weights, one-step delay per block; If False, floating weights are used \\
--lava\_clip & -- & 0 & Gradient-norm clipping of Lava clients \\
--ANN & -- & False & ANN-to-SNN training/Sinabs conversion\\
--ANN --qcfs & -- & False & ANN-to-SNN training/QCFS conversion \\
--stdp$^{\lozenge}$ & -- & False & Basic FL with STDP training of SNN in Fig.~\ref{fig:arch-stdp} using Brian~2\\
--stdp\_budget & $S_b$ & $2\cdot10^{5}$ & Simulation budget \\
--stdp\_test & -- & All & Number of samples in test set used\\
\addlinespace[1.5pt]
\multicolumn{4}{@{}l}{\textit{Client-level centralized learning}} \\
--local & -- & False & Each client trains alone (no FL) \\
--local\_budget & -- & 500 & Number of local epochs \\
\multicolumn{4}{@{}l}{\textit{Basic FL (default)}} \\
--clients\_per\_round & $P$ & 2 & Clients selected per round \\
\addlinespace[1.0pt]
\bottomrule
\end{tabular*}
\end{minipage}\hfill
\begin{minipage}[t]{0.495\textwidth}
\begin{tabular*}{\linewidth}[t]{@{\extracolsep{\fill}}>{\ttfamily}l l l >{\raggedright\arraybackslash}p{3.3cm}@{}}
\toprule
\textrm{\textbf{Flag}} & \textbf{Symbol} & \textbf{Default} & \textbf{Description} \\
\midrule
\addlinespace[1.5pt]
\multicolumn{4}{@{}l}{\textit{Hierarchical FL}} \\
--hfl & -- & False & Enables hierarchical FL \\
--num\_edge\_servers & $N_e$ & 3 & Number of edge servers \\
--edge\_rounds & $R_e$ & 8 & Edge rounds per global round \\
--edge\_client\_fraction & $\rho$ & 0.1 & Fraction of clients selected per edge round\\
\multicolumn{4}{@{}l}{\textit{Asynchronous FL}} \\
--async & -- & False & Enables asynchronous FL \\
--async\_batch\_size & $B$ & 5 & Number of client updates before aggregation\\
--async\_kappa & $\gamma$ & 0.5 & Utility scaling constant \\
--min\_train\_time & $T_{tr}^i$ & 1 & Lower bound of $T_{tr}^i$ \\
--max\_train\_time & $T_{tr}^i$ & 5 & Upper bound of $T_{tr}^i$ \\
\addlinespace[1.5pt]
\multicolumn{4}{@{}l}{\textit{Heterogeneous FL}} \\
--hetero & -- & False & snnTorch + Lava/SLAYER clients \\
--hetero2$^{*}$ & -- & False & Backpropagation (snnTorch) + ANN-to-SNN clients \\
--hetero\_snn\_lr & -- & $10^{-2}$ & snnTorch learning rate (\texttt{--hetero} mode) \\
--hetero\_lava\_lr & -- & $10^{-4}$ & Lava/SLAYER learning rate (\texttt{--hetero} mode) \\
--eval\_global\_lava & -- & False & Also evaluates the global model on Lava/SLAYER (\texttt{--hetero} mode)\\
\addlinespace[1.5pt]
\multicolumn{4}{@{}l}{\textit{Vertical FL}} \\
--vfl\_split & -- & False & Split mode\\
--vfl\_no\_split & -- & False & No-split mode \\
\addlinespace[1.5pt]
\multicolumn{4}{@{}l}{\textit{Auxiliary}} \\
--inference & -- & False & Evaluates a saved model \\
--model\_path & -- & -- & Path of the saved model \\
--skip\_local\_eval & -- & False & Skips the client model evaluation\\
--clean & -- & False & Clears the dataset cache \\
--data\_path & -- & \texttt{data/} & Dataset directory \\
--num\_workers & -- & 4 & Data-loader workers \\
--limit\_samples & -- & all & Number of samples in training set used \\
\addlinespace[8.5pt]
\bottomrule
\end{tabular*}
\end{minipage}

\smallskip
\begin{minipage}{\textwidth}
\scriptsize
$^{\dagger}$Exceptions to the common flags: vertical FL does not use \texttt{--local\_epochs}, \texttt{--iid}, \texttt{--dirichlet\_alpha}, or \texttt{--no\_delta}; $^{\lozenge}$STDP does not use \texttt{--local\_epochs}, \texttt{--timesteps}, \texttt{--batch\_size}, or \texttt{--no\_delta}; the asynchronous modes always exchange full model parameters, i.e.,  \texttt{--no\_delta} is set to True. $^{*}$ANN- or SNN-domain aggregation in \texttt{--hetero2} is set by \texttt{hetero2\_qcfs} in \texttt{config.py} (the default is SNN-domain aggregation).
\end{minipage}\vspace{-0.5cm}
\end{table*}

\begin{table*}[!t]
\centering
\caption{Command lines of the experiments of Section~\ref{sec:results}. Each command illustrates an example run for a specific SNN model, dataset, $N$, $P$, and data partitioning strategy.}
\label{tab:commands}
\scriptsize
\setlength{\tabcolsep}{4pt}
\renewcommand{\arraystretch}{1.1}
\begin{tabular}{@{}p{1.3cm} >{\raggedright\arraybackslash}p{2.6cm} >{\ttfamily\raggedright\arraybackslash}p{\dimexpr\textwidth-4.5cm\relax}@{}}
\toprule
\textbf{Section} & \textbf{FL mode} & \textrm{\textbf{Command line}} \\
\midrule
\ref{subsec:local-vs-fl} & Client-level centralized learning & --dataset~nmnist --local --model~models.py:NMNIST\_Hetero\_Net --num\_clients~100 --local\_budget~50 --non\_iid --dirichlet\_alpha~0.5 \\
\ref{subsec:basic-results} & Basic FL, snnTorch & --dataset~nmnist --model~models.py:NMNIST\_Hetero\_Net --num\_clients~100 --clients\_per\_round~10 --global\_rounds~100 --local\_epochs~5 --non\_iid --dirichlet\_alpha~0.5 \\
\ref{subsec:basic-results} & Basic FL, Lava/SLAYER & --dataset~shd --lava --model~models.py:SlayerDenseSNN --num\_clients~100 --clients\_per\_round~10 --global\_rounds~100 --local\_epochs~5 --non\_iid --dirichlet\_alpha~0.5 \\
\ref{subsec:stdp-results} & Basic FL, STDP & --dataset~mnist --stdp --model stdp.py:build\_stdp\_network --num\_clients~100 --clients\_per\_round~10 --global\_rounds~100 --stdp\_budget~200000 --stdp\_test 1000 --non\_iid --dirichlet\_alpha~0.5 \\
\ref{subsec:hierarchical-results} & Hierarchical FL & --dataset~nmnist --hfl --model~models.py:NMNIST\_Hetero\_Net --num\_clients~100 --global\_rounds~50 --num\_edge\_servers~3 --edge\_rounds~8 --edge\_client\_fraction~0.1 --local\_epochs~5 --non\_iid --dirichlet\_alpha~0.5 \\
\ref{subsec:hetero-results} & Heterogeneous FL, snnTorch + Lava/\allowbreak SLAYER & --dataset~nmnist --hetero --model~models.py:NMNIST\_Hetero\_Net,SlayerConvSNN --hetero\_snn\_lr~1e-2 --hetero\_lava\_lr~1e-4 --num\_clients~100 --clients\_per\_round~10 --global\_rounds~100 --local\_epochs~5 --non\_iid --dirichlet\_alpha~0.5 \\
\ref{subsec:hetero-results} & Basic FL, ANN-to-SNN (Sinabs) & --dataset~nmnist --ANN --model~models.py:NMNIST\_Hetero\_ANN --num\_clients~100 --clients\_per\_round~10 --global\_rounds~100 --local\_epochs~5 --non\_iid --dirichlet\_alpha~0.5 \\
\ref{subsec:hetero-results} & Basic FL, ANN-to-SNN (QCFS) & --dataset~nmnist --ANN --qcfs --model~models.py:NMNIST\_Hetero\_ANN,NMNIST\_Hetero\_Net --num\_clients~100 --clients\_per\_round~10 --global\_rounds~100 --local\_epochs~5 --non\_iid --dirichlet\_alpha~0.5 \\
\ref{subsec:hetero-results} & Heterogeneous FL, snnTorch + ANN-to-SNN & --dataset~nmnist --hetero2 --model~models.py:NMNIST\_Hetero\_Net,NMNIST\_Hetero\_ANN --num\_clients~100 --clients\_per\_round~10 --global\_rounds~100 --local\_epochs~5 --non\_iid --dirichlet\_alpha~0.5 \\
\ref{subsec:async-results} & Asynchronous FL & --dataset~nmnist --async --model~models.py:NMNIST\_Hetero\_Net --num\_clients~100 --global\_rounds~100 --async\_batch\_size~5 --async\_kappa~0.5 --min\_train\_time~1 --max\_train\_time~5 --local\_epochs~5 --non\_iid --dirichlet\_alpha~0.5 \\
\ref{subsec:vfl-results} & Vertical FL, split mode & --dataset~nmnist --vfl\_split --model~models.py:VFLBottomModel,VFLTopModel --num\_clients~2 --global\_rounds~100 \\
\ref{subsec:vfl-results} & Vertical FL, no-split mode & --dataset~nmnist --vfl\_no\_split --model~models.py:VFLNoSplitClientModel --num\_clients~2 --global\_rounds~100 \\
\ref{subsec:hier-async-results}& Hierarchical/\allowbreak asynchronous/\allowbreak heterogeneous FL & --dataset~nmnist --hfl --async --hetero --model~models.py:NMNIST\_Hetero\_Net,SlayerConvSNN --num\_clients~100 --global\_rounds~100 --num\_edge\_servers~3 --edge\_rounds~8 --async\_batch\_size~5 --async\_kappa~0.5 --min\_train\_time~1 --max\_train\_time~5 --hetero\_snn\_lr~1e-2 --hetero\_lava\_lr~1e-4 --local\_epochs~5 --non\_iid --dirichlet\_alpha~0.5 \\
\ref{subsec:vfl-hetero-results} & Heterogeneous/\allowbreak vertical FL & --dataset~nmnist --vfl\_split --hetero --model~models.py:VFLBottomModel,LavaVFLBottomModel,VFLTopModel --num\_clients~2 --global\_rounds~100 \\
\bottomrule
\end{tabular}
\end{table*}

\section{Case studies}
\label{sec:case_studies}

Herein, we present the datasets and SNN models used in the demonstrations of Section~\ref{sec:results}.

\subsection{Datasets}\label{subsec:datasets}

We use MNIST and four neuromorphic datasets. For the latter, the input samples are represented as tensors of dimensions $(C,H,W,T)$, as defined in Eq. (\ref{eq:input_tensor}). For N-MNIST, IBM DVS Gesture, and CIFAR10-DVS, each recording is divided into $T=16$ time bins and the events within each bin are accumulated, so that a tensor entry is the number of events of a pixel in that bin instead of a binary value. An entry larger than one is equivalent to that many input spikes arriving in the same timestep. For SHD, the bins are 1~ms long and the entries are binary.

\subsubsection{MNIST~\cite{LeCoBu98}}

It contains $60{,}000$ training and $10{,}000$ test images of handwritten digits from 0 to 9, represented as $28\times28$ grayscale pixels. 

\subsubsection{N-MNIST~\cite{OJCT15}}

It records MNIST images displayed on a monitor using a DVS performing saccadic motions. It preserves the MNIST training/test split. Events are denoised with a $10$~ms filter and binned into samples of tensor shape $(2,34,34, 16)$.

\subsubsection{IBM DVS Gesture~\cite{ATBM17}}

It contains 11 gesture classes, such as hand clapping, hand wave, arm movement, air guitar, etc., recorded under different illumination conditions with a DVS128 camera. We use the Tonic framework's~\cite{lenz_gregor_2021_5079802} split of $1{,}077$ training and $264$ test samples, denoised with a $10$~ms filter and binned into samples of tensor shape $(2,128,128, 16)$.

\subsubsection{CIFAR10-DVS~\cite{10.3389/fnins.2017.00309}}

It contains $10{,}000$ recordings obtained by moving CIFAR-10 images relative to a DVS, where the images belong to different object classes, such as airplane, automobile, cat, deer, dog, etc.~\cite{alex2009learning}. We downsample the representation from $(2,128,128, 16)$ to $(2,48,48, 16)$ and use a $9{,}000$/$1{,}000$ training/test split.

\subsubsection{SHD~\cite{heidelberg}}

It contains spoken digits from 0 to 9 in English and German, forming 20 classes. An artificial cochlear model converts the audio into spike trains across $700$ channels. Samples span approximately one second and are binned into $T=1000$ timesteps with an interval of $1$~ms, producing tensors of shape $(700,1,1,1000)$. The dataset contains $8{,}156$ training and $2{,}264$ test samples.

\subsection{SNN Architectures}

\begin{figure}[t]
  \centering
  \begin{subfigure}{\linewidth}
    \centering
    \includegraphics[width=1\linewidth]{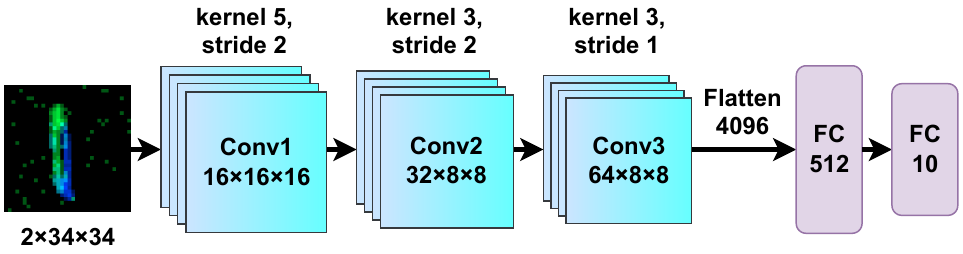}
    \caption{N-MNIST/MNIST SNN.}
    \label{fig:arch-nmnist}
  \end{subfigure}

  \vspace{0.6em}
  \begin{subfigure}{\linewidth}
    \centering
    \includegraphics[width=1\linewidth]{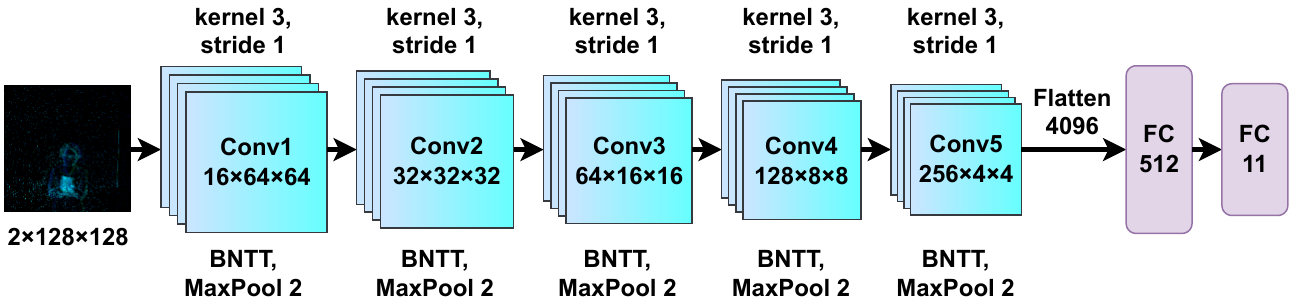}
    \caption{IBM DVS Gesture SNN.}
    \label{fig:arch-gesture}
  \end{subfigure}

  \vspace{0.6em}
  \begin{subfigure}{\linewidth}
    \centering
    \includegraphics[width=1\linewidth]{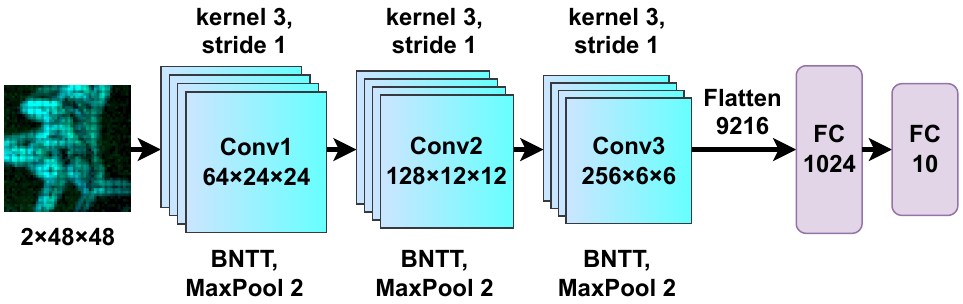}
    \caption{CIFAR10-DVS SNN.}
    \label{fig:arch-cifar}
  \end{subfigure}

  \vspace{0.6em}
  \begin{subfigure}{\linewidth}
    \centering
    \includegraphics[width=1\linewidth]{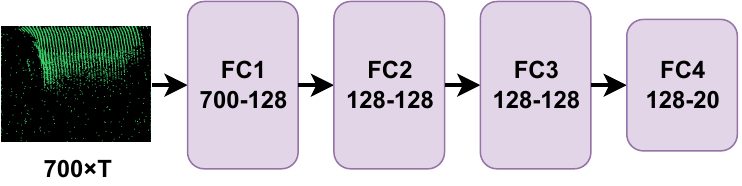}
    \caption{SHD SNN.}
    \label{fig:arch-shd}
  \end{subfigure}

  \vspace{0.6em}
  \begin{subfigure}{\linewidth}
    \centering
    \includegraphics[width=0.9\linewidth]{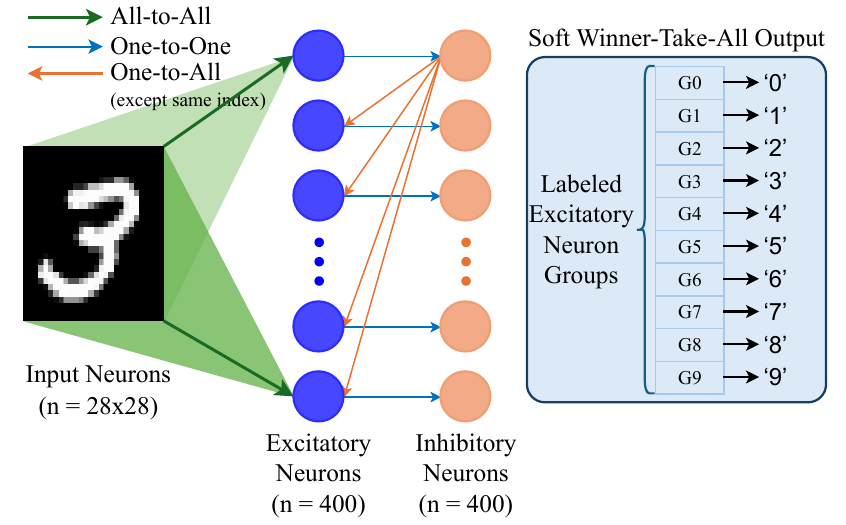}
    \caption{STDP-trained SNN on MNIST~\cite{DiehlCook15, JoSt25}.}
    \label{fig:arch-stdp}
  \end{subfigure}

  \caption{SNN model architectures used in basic FL,  hierarchical FL, heterogeneous FL, asynchronous FL, and in combinations of these three configurations (i.e., all cases except vertical FL).}
  \label{fig:architectures}
\end{figure}

\begin{figure*}[t]
  \centering
  \begin{subfigure}{0.49\textwidth}
    \centering
    \includegraphics[width=1\linewidth]{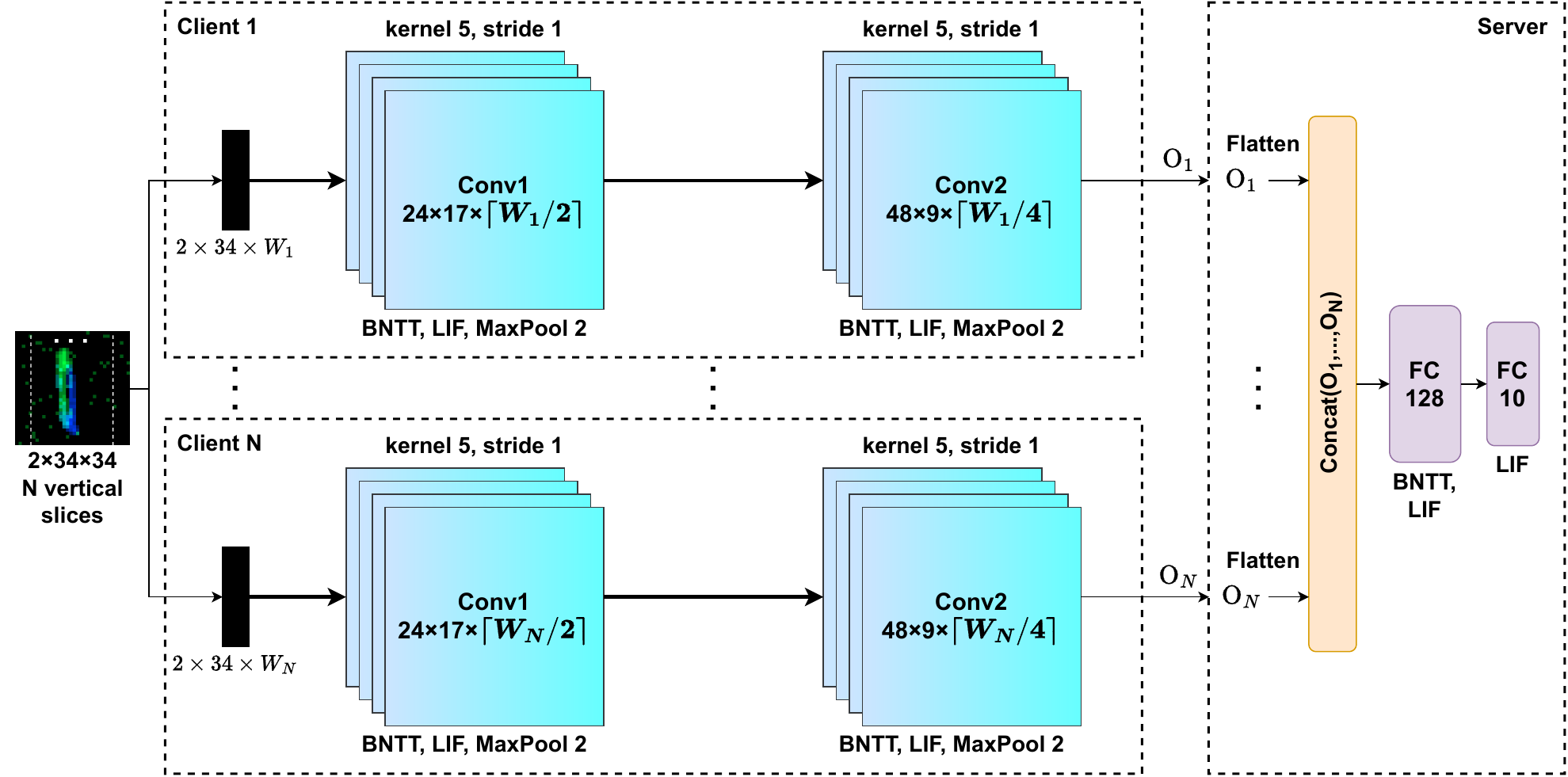}
    \caption{Split mode, N-MNIST.}
    \label{fig:vfl-split-nmnist}
  \end{subfigure}\hfill
  \begin{subfigure}{0.49\textwidth}
    \centering
    \includegraphics[width=1\linewidth]{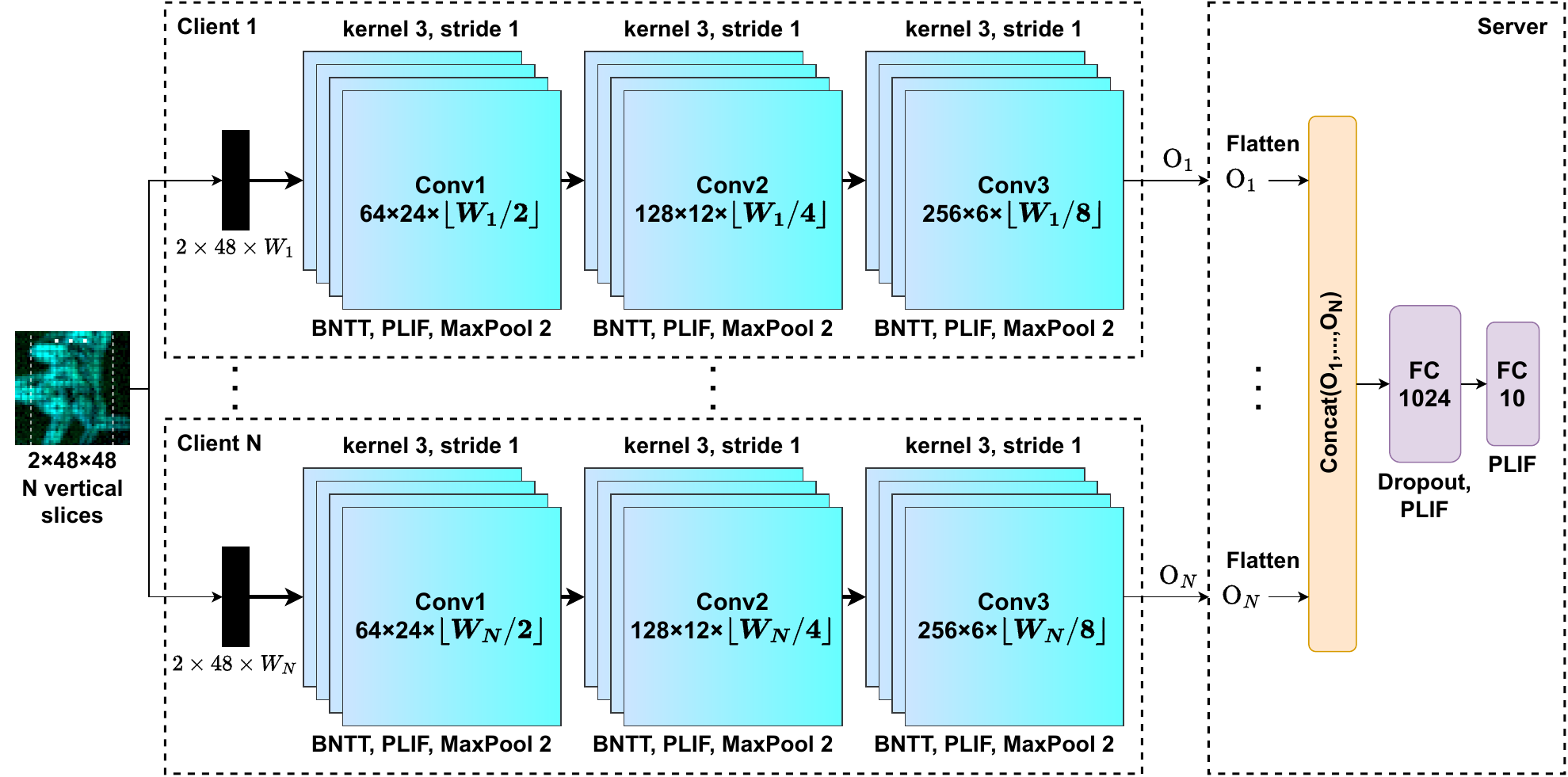}
    \caption{Split mode, CIFAR10-DVS.}
    \label{fig:vfl-split-cifar}
  \end{subfigure}

  \vspace{0.6em}
  \begin{subfigure}{0.49\textwidth}
    \centering
    \includegraphics[width=1\linewidth]{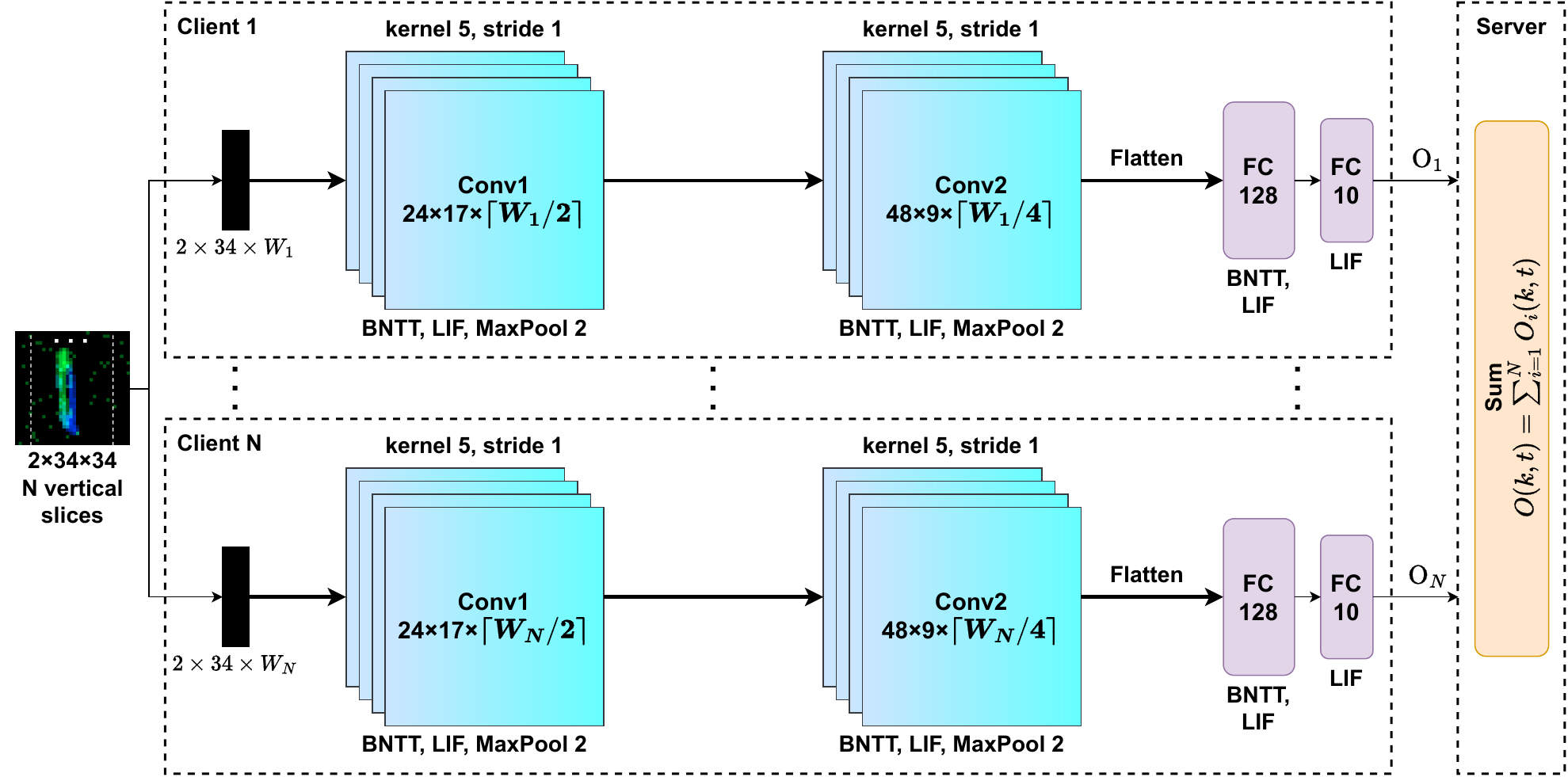}
    \caption{No-split mode, N-MNIST.}
    \label{fig:vfl-nosplit-nmnist}
  \end{subfigure}\hfill
  \begin{subfigure}{0.49\textwidth}
    \centering
    \includegraphics[width=1\linewidth]{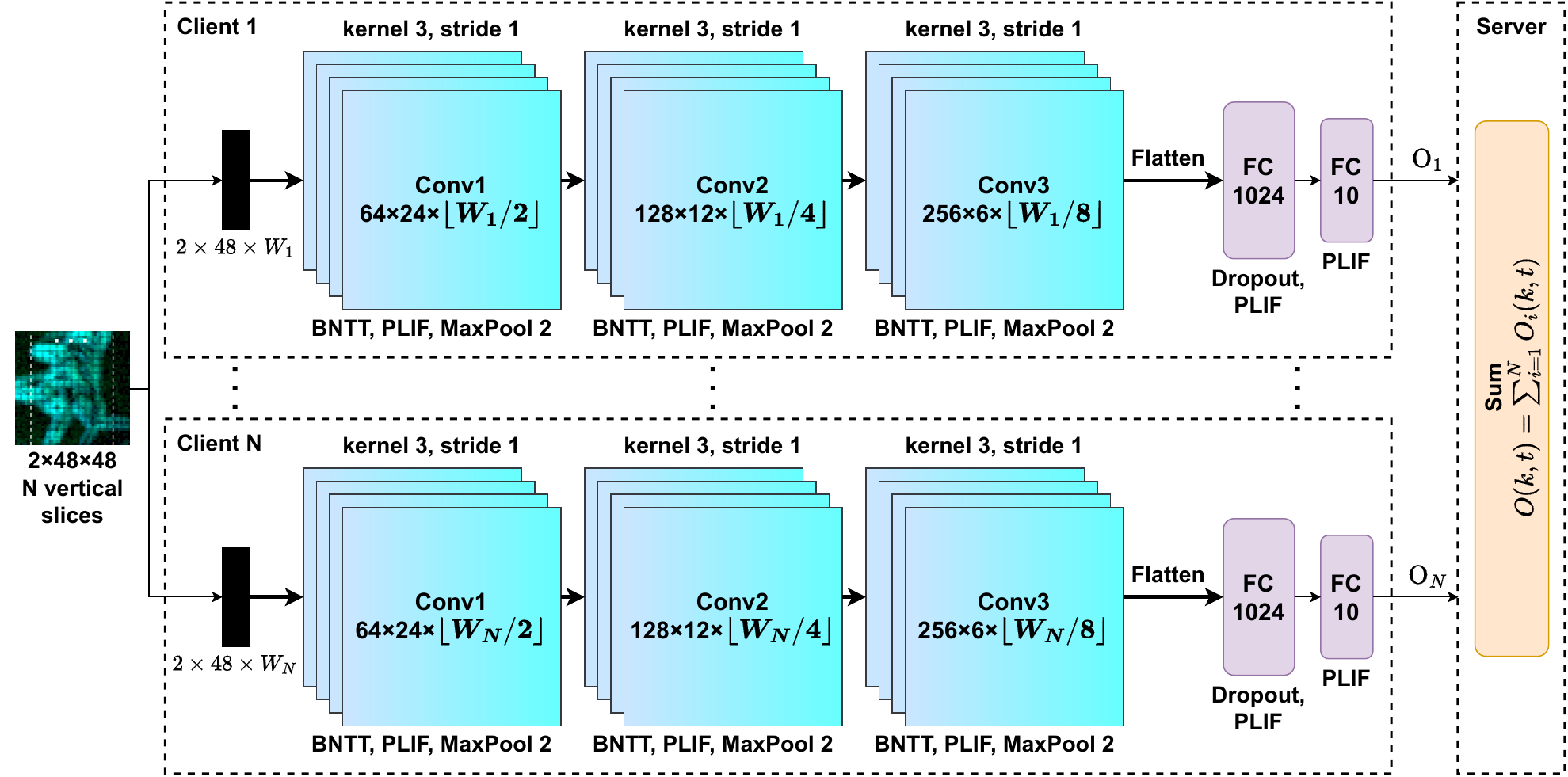}
    \caption{No-split mode, CIFAR10-DVS.}
    \label{fig:vfl-nosplit-cifar}
  \end{subfigure}

  \vspace{0.6em}
  \begin{subfigure}{0.49\textwidth}
    \centering
    \includegraphics[width=1\linewidth]{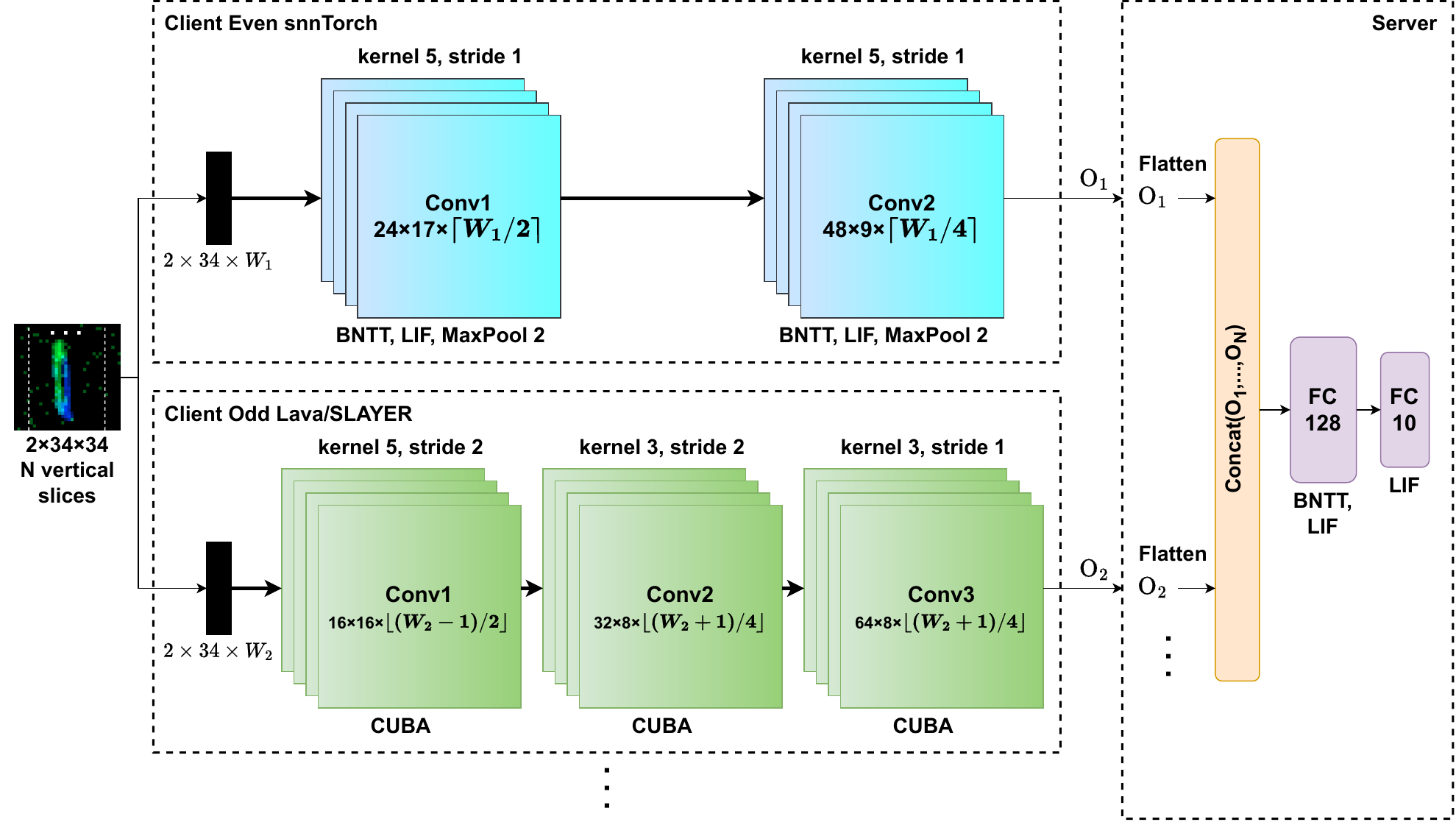}
    \caption{Heterogeneous split mode, N-MNIST.}
    \label{fig:vfl-het-nmnist}
  \end{subfigure}\hfill
  \begin{subfigure}{0.49\textwidth}
    \centering
    \includegraphics[width=1\linewidth]{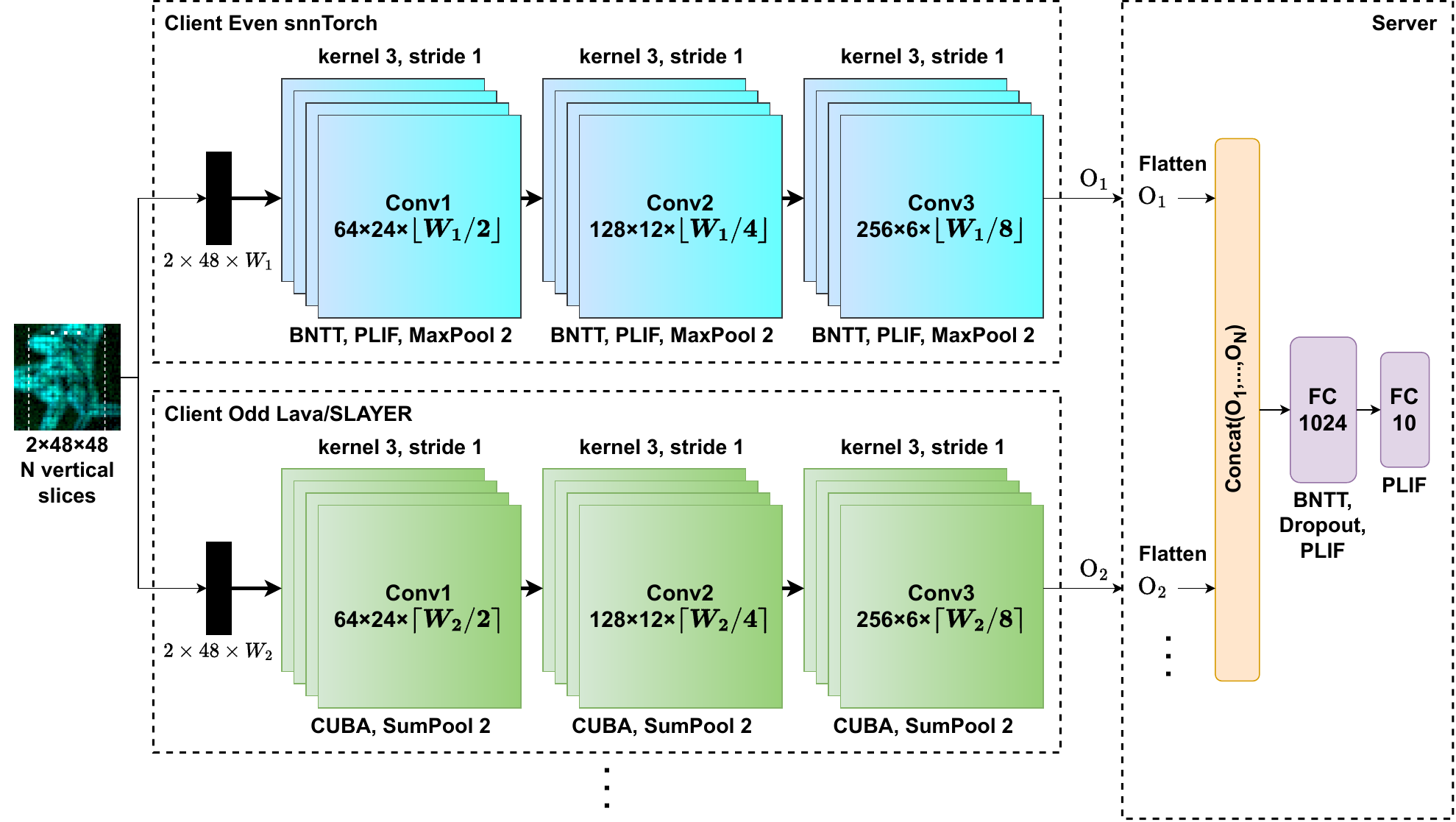}
    \caption{Heterogeneous split mode, CIFAR10-DVS.}
    \label{fig:vfl-het-cifar}
  \end{subfigure}

  \caption{SNN model architectures for vertical FL.}
  \label{fig:vfl-architectures}
\end{figure*}

Fig.~\ref{fig:architectures} presents the SNN model architectures trained on the datasets in Section \ref{subsec:datasets} in the case of basic FL, hierarchical FL, heterogeneous FL, asynchronous FL, and in the case of combinations of these last three configurations. Fig.~\ref{fig:vfl-architectures} presents the SNN model architectures trained on the N-MNIST and CIFAR10-DVS datasets in the vertical FL and heterogeneous vertical FL modes. Figs.~\ref{fig:architectures} and~\ref{fig:vfl-architectures} detail the architectures, including layer types and configurations, the number of neurons and feature maps per layer, and the kernel sizes and strides for convolutional layers. The STDP-trained SNN in Fig. \ref{fig:arch-stdp} will be presented in more detail in Section \ref{subsec:STDP-trained_SNN}. 

Table~\ref{tab:snn_parameters} summarizes the neuron and local training parameters across datasets, SNN training frameworks, SNN training algorithms, and FL architectures. These SNN models are included in the GitHub repository for reproducibility of results.

\begin{table*}[t]
\centering
\caption{Neuron and local training settings of the SNN models. The upper panel reports the settings for the basic FL that uses the centralized, synchronous, homogeneous,  and horizontal configurations, as well as for the hierarchical configuration. The middle panel reports the settings for the other FL configurations. The last panel is devoted to STDP training. Parameter naming conventions in the upper and middle panels are consistent with those used in the snnTorch and Lava/SLAYER frameworks. The STDP-trained SNN follows the parameter naming conventions of \cite{JoSt25}.}
\label{tab:snn_parameters}
\scriptsize
\setlength{\tabcolsep}{3pt}
\renewcommand{\arraystretch}{1.15}

\begin{tabular*}{\textwidth}{@{}l@{\extracolsep{\fill}}cccccc@{}}
\toprule
\multicolumn{7}{@{}l}{\textbf{Basic FL and hierarchical FL architectures}} \\
\midrule
\toprule
& \textbf{N-MNIST}
& \textbf{N-MNIST}
& \textbf{N-MNIST}
& \textbf{IBM DVS Gesture}
& \textbf{CIFAR10-DVS}
& \textbf{SHD} \\
& snnTorch
& Lava/SLAYER
& ANN-to-SNN
& snnTorch
& snnTorch
& Lava/SLAYER \\
\midrule

Neuron model
& LIF
& \shortstack{CUBA}
& \shortstack{ReLU / QCFS}
& LIF
& \shortstack{PLIF}
& \shortstack{CUBA}\\

Membrane leak factor
&$\beta=0.9$
&--
&--
&$\beta=0.95$
&$\beta_0=0.5$, $\beta\in[0.01,0.99]$
&--\\

Current, Voltage decay
&--
&$\delta_I=0.25,\delta_V=0.03$
&--
&--
&--
&$\delta_I=0.5,\delta_V=0.001$\\

Firing threshold
&$\vartheta=1.0$
&$\vartheta=1.0$
&--
&$\vartheta=1.0$
&$\vartheta=1.0$
&$\vartheta=1.5$\\

Surrogate gradient
& ATan
& \shortstack{SLAYER\\($\tau=0.03$, $s=3$)}
& --
& ATan
& ATan
& \shortstack{SLAYER\\($\tau=1$, $s=1$)} \\

Normalization / dropout
& -- / $0$
& -- / $0$
& -- / $0$
& BNTT / $0.7$
& BNTT / $0.5$
& -- / $0$ \\

\shortstack[l]{Loss (target rates,\\correct/incorrect)}
& \shortstack{Spike-count MSE\\($0.8/0.2$)}
& \shortstack{Spike-rate MSE\\($0.8/0.2$)}
& \shortstack{MSE\\($0.8/0.2$)}
& \shortstack{Spike-count MSE\\($0.8/0.2$)}
& \shortstack{Spike-count MSE\\($0.7/0.2$)}
& \shortstack{Spike-rate MSE\\($0.25/0.01$)} \\

Optimizer, Momentum
& SGD, $m=0.9$
& Adam
& SGD, $m=0.9$
& SGD, $m=0.9$
& SGD, $m=0.85$--$0.95$
& Adam \\

Learning rate, scheduler
& $10^{-2}$, constant
& $10^{-3}$, constant
& $10^{-2}$, constant
& $5\times10^{-3}$, cosine
& $10^{-1}$ (peak), OneCycle
& $10^{-3}$, constant \\

Weight decay
& $0$
& $0$
& $10^{-4}$
& $10^{-2}$
& $5\times10^{-4}$
& $0$ \\

Gradient-norm clipping
& $1.0$
& --
& $1.0$
& $1.0$
& $1.0$
& -- \\

Data augmentation
& --
& --
& --
& \shortstack{Random crop,\\rotation ($\pm10^\circ$)}
& \shortstack{Random rotation\\($\pm10^\circ$), crop}
& -- \\

Timesteps, batch size
& $T=16,B=32$
& $T=16,B=32$
& $T=16,B=32$
& $T=16,B=32$
& $T=16,B=32$
& $T=1000,B=32$ \\

\bottomrule
\end{tabular*}

\medskip

\begin{tabular*}{\textwidth}{@{}l@{\extracolsep{\fill}}ll@{}}
\toprule
\multicolumn{3}{@{}l}{\textbf{Other FL architectures}} \\
\midrule
Heterogeneous (SNN training framework) & N-MNIST & Learning rate $10^{-2}$ for snnTorch and $10^{-4}$ for Lava clients \\
Heterogeneous (SNN training algorithm) & N-MNIST & snnTorch clients: learning rate $10^{-3}$ \\
Asynchronous & IBM DVS Gesture & Learning rate $10^{-1}$, weight decay $5\times10^{-4}$ \\
Asynchronous & CIFAR10-DVS & Weight decay $10^{-4}$ \\
Hierarchical/asynchronous/heterogeneous & N-MNIST & Learning rate $10^{-2}$ for snnTorch and $10^{-4}$ for Lava clients \\
Vertical & N-MNIST & BNTT in the snnTorch models \\
Vertical & CIFAR10-DVS & Weight decay $10^{-4}$, OneCycle schedule over the $R$ rounds \\
Heterogeneous/vertical & N-MNIST, CIFAR10-DVS & Lava/SLAYER clients: learnable $\delta_I$, $\delta_V$; clipping $1.0$\\
Heterogeneous/vertical & CIFAR10-DVS & Lava/SLAYER clients: CUBA parameters of N-MNIST; Adam with OneCycle \\
\bottomrule
\end{tabular*}

\medskip

\begin{tabular*}{\textwidth}{@{}l@{\extracolsep{\fill}}l@{\hspace{1.5em}}l@{\extracolsep{\fill}}l@{}}
\toprule
\multicolumn{4}{@{}l}{\textbf{STDP training of SNN model in Fig.~\ref{fig:arch-stdp} with Brian~2.}} \\
\midrule

Neurons (input / exc. / inh.)
& $784/400/400$
& Membrane time constants (exc./inh.)
& $\tau_m=100/10$ ms \\

Resting potentials (exc./inh.)
& $E_{rest}=-65/{-60}$ mV
& Reset potentials (exc./inh.)
& $E_{reset}=-65/{-45}$ mV \\

Base threshold (exc./inh.)
& $v_{thres}=-72/{-40}$ mV
& Refractory periods (exc./inh.)
& $T_{ref}=5/2$ ms \\

Threshold offset (initial / increment per spike)
& $\theta=20/0.05$ mV
& Threshold-offset decay time 
& $10^{7}$ ms \\

Synaptic time constants (exc./inh.)
& $\tau_{g_e}=1$, $\tau_{g_i}=2$ ms
& Synaptic reversal potentials
& $E_{exc,inh}=0,-100$ mV \\

Fixed weights (exc.$\to$inh. / inh.$\to$exc.)
& $10.4/17.0$
& & \\

STDP traces  
& $\tau_{\mathrm{pre}}=$20 ms, $\tau_{\mathrm{post1}}=$20 ms, $\tau_{\mathrm{post2}}=$40 ms
& Potentiation / depression
& $A^{+}/A^{-}=10^{-2}/10^{-4}$ \\

Weight bounds during training
& $[0,1]$
& Pixel intensity range
& $p\in[0,255]$ \\

Input presentation / resting interval
& $350/150$ ms
& Input rate at pixel intensity $p$
& $p/4$ Hz \\

\bottomrule
\end{tabular*}

\smallskip
\begin{minipage}{\textwidth}
\end{minipage}
\end{table*}

\section{Results}\label{sec:results}

We evaluate \textit{Spike-FL} on different FL architectures, covering all five main architectures (basic, hierarchical, asynchronous, heterogeneous, and vertical FL), as well as two more complex configurations: hierarchical/asynchronous/heterogeneous FL and heterogeneous/vertical FL. The FL architectures are demonstrated across different SNN models, datasets, SNN training frameworks, and SNN training algorithms.

We conduct the experiments on an NVIDIA A100 GPU using snnTorch v0.9.4, Lava-DL v0.6.0, and Brian~2 v2.6.0. 

For non-IID data partitioning, we set $\alpha=0.5$. Unless otherwise specified, clients send delta updates to their respective connected server. We report the highest accuracy on the test set for the global model during each run except STDP training and homogeneous ANN-to-SNN conversion, where the runs are evaluated once after the final round.

\subsection{Basic FL vs. client-level centralized learning}
\label{subsec:local-vs-fl}

In this experiment, we compare the collaborative basic FL
with client-level centralized learning where each client trains independently its own model using only its local dataset. Local training datasets are created using non-IID data partitioning. We consider the basic FL architecture with $R=100$, $E=5$, and $N/P\in\{10/2,20/5,100/10\}$. For each $N/P$ configuration, we independently train individual models for the $N$ clients using their respective local dataset. To ensure a fair comparison, each model is trained for the same number of local epochs that a client would perform in the FL setting, i.e., $R E \frac{P}{N}$. Both the basic FL and independently trained models are evaluated on the same test set. For client-level centralized learning, we report the mean, median, minimum, and maximum accuracy across the $N$ clients. For basic FL, we report the final accuracy obtained after the last communication round. The experiment is conducted using the SNN model of Fig.~\ref{fig:arch-nmnist} trained on N-MNIST in snnTorch.

\begin{figure}[!tb]
  \centering
  \includegraphics[width=1.0\linewidth]{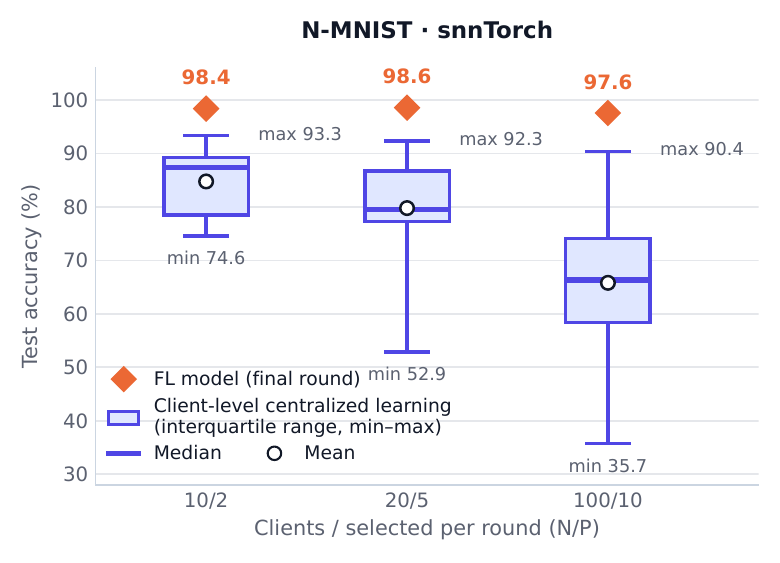}
  \caption{Basic FL vs. client-level centralized learning.}
  \label{fig:local}
\end{figure}

The results shown in Fig.~\ref{fig:local}  demonstrate that basic FL consistently achieves higher accuracy across all $N/P$ configurations, outperforming the best-performing individual client model. As $N$ increases, individual client accuracies decrease and become more dispersed, reflecting the reduced number of samples available to each client. In contrast, FL accuracy remains stable, thereby widening the accuracy gap between FL and client-level centralized learning as $N$ increases.

\subsection{Basic FL}\label{subsec:basic-results}

\begin{figure*}[!t]
\centering
\includegraphics[width=\textwidth]{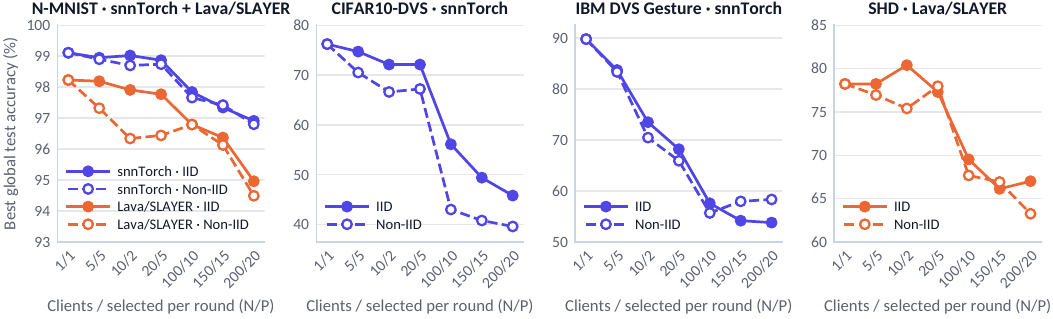}
\caption{Basic FL vs. centralized learning (configuration $1/1$ corresponds to a single client holding the entire training set).}
\label{fig:sync-results}
\end{figure*}

In this experiment, we evaluate the basic FL architecture and compare it against centralized learning, where a single client holds the entire dataset. Centralized learning is implemented using the $N/P=1/1$ configuration of basic FL. The experiments cover the four neuromorphic datasets: N-MNIST, IBM DVS Gesture, CIFAR10-DVS, and SHD. The N-MNIST SNN is trained using both snnTorch and Lava/SLAYER, while the IBM DVS Gesture and CIFAR10-DVS SNNs are trained using snnTorch, and the SHD SNN is trained using Lava/SLAYER. Backpropagation is used as the underlying training algorithm in all experiments. 

The FL settings are kept consistent across all experiments. We consider both IID and non-IID data partitioning, and set $R=100$, $E=5$, and $N/P\in \{5/5, 10/2, 20/5, 100/10, 150/15, 200/20\}$.

The results are demonstrated in Fig.~\ref{fig:sync-results}. For N-MNIST, under IID data partitioning, accuracy decreases by 2.2 percentage points (pp) with snnTorch and 3.3~pp with Lava/SLAYER when moving from the $1/1$ to the $200/20$ configuration. The accuracy gap between IID and non-IID partitioning remains below 0.32~pp with snnTorch, while it reaches 1.57~pp with Lava/SLAYER. Overall, snnTorch achieves 0.8--2.4~pp higher accuracy than Lava/SLAYER. Although both implementations use the same SNN model topology shown in Fig.~\ref{fig:arch-nmnist}, they differ in their neuron model and local training settings (see Table~\ref{tab:snn_parameters}).  

For IBM DVS Gesture, CIFAR10-DVS, and SHD, accuracy generally decreases as $N$ increases, reflecting the smaller training sets available in these datasets compared to N-MNIST. The degradation is already noticeable at low $N$ for IBM DVS Gesture, which has the smallest dataset, and progresses steadily up to the $100/10$ configuration. In contrast, for CIFAR10-DVS and SHD, the accuracy drop becomes pronounced from the $20/5$ configuration onwards. Under IID partitioning, the accuracy loss between the $1/1$ and $200/20$ configurations reaches 11.2, 30.4, and 36.0~pp for SHD, CIFAR10-DVS, and IBM DVS Gesture, respectively. The substantial degradation observed for CIFAR10-DVS and IBM DVS Gesture at $N=200$ is expected, as each client holds, on average, only 45 and 5 training samples, respectively, severely limiting the amount of data available for local training.

\subsection{Basic FL with STDP training}\label{subsec:STDP-trained_SNN}

\begin{figure}[!tb]
\centering
\includegraphics[width=\linewidth]{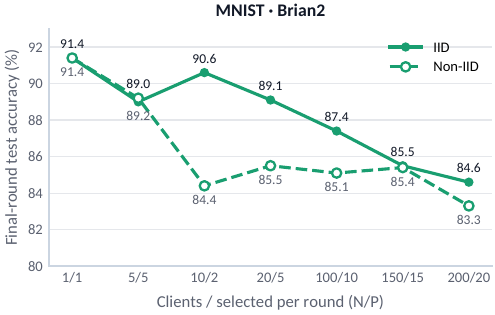}
\caption{Basic FL with STDP training.}
\label{fig:stdp-results}
\end{figure}
\label{subsec:stdp-results}

In this experiment, we employ the SNN model in Fig.~\ref{fig:arch-stdp} trained with STDP on MNIST using Brian 2 and we perform the basic FL.

The input is fully connected to the excitatory layer, and only these synapses are trained by STDP. The architecture uses conductance-based LIF neurons \cite{DiehlCook15, JoSt25}. Following the training procedure in \cite{DiehlCook15, JoSt25}, learning is separated into two stages: an unsupervised training stage and a post-hoc labeling stage. We adapt the pair-based STDP rule described
in Section \ref{subsubsec:STDP}. We retain the presynaptic trace $x_{\mathrm{pre}}(t)=\exp\left(-\frac{t-t_{\mathrm{pre}}}{\tau_{\mathrm{pre}}}\right)$ and use two postsynaptic traces, $x_{\mathrm{post1}}(t)=\exp\left(-\frac{t-t_{\mathrm{post}}}{\tau_{\mathrm{post1}}}\right)$ and $x_{\mathrm{post2}}(t)=\exp\left(-\frac{t-t_{\mathrm{post, prev}}}{\tau_{\mathrm{post2}}}\right)$, instead of one. Here, $x_{\mathrm{post2}}$ retains activity from the preceding postsynaptic spike at $t_{\mathrm{post,prev}}$, and $\Delta t_{\mathrm{post}}=t_{\mathrm{post}}-t_{\mathrm{post,prev}}>0$ is the time between the two postsynaptic spikes. The resulting weight increase (potentiation) is triplet-based and proportional to $x_{\mathrm{pre}}x_{\mathrm{post2}}$ when a
postsynaptic spike at $t_{\mathrm{post}}$ occurs after a presynaptic spike, e.g. $\Delta t=t_{\mathrm{post}}-t_{\mathrm{pre}}>0$. The weight decrease (depression) retains its pair-based form and is proportional to $x_{\mathrm{post1}}$ when a presynaptic spike at $t_{\mathrm{pre}}$ follows a postsynaptic spike ($\Delta t<0$). The modified weight update from Eq. \eqref{eq:stdp} is
\begin{equation}
\begin{aligned}
\Delta w_{\mathrm{syn}}
&=
\begin{cases}
A^+x_{\mathrm{pre}}(t_{\mathrm{post}})
   x_{\mathrm{post2}}(t_{\mathrm{post}}),
   & \Delta t>0,\\
-A^-x_{\mathrm{post1}}(t_{\mathrm{pre}}),
   & \Delta t<0,
\end{cases}\\
&=
\begin{cases}
A^+e^{-\Delta t/\tau_{\mathrm{pre}}
       -\Delta t_{\mathrm{post}}/\tau_{\mathrm{post2}}},
   & \Delta t>0,\\
-A^-e^{\Delta t/\tau_{\mathrm{post1}}},
   & \Delta t<0.
\end{cases}
\end{aligned}
\label{eq:stdp-adapted}
\end{equation}
 
Each excitatory neuron in the second layer is paired one-to-one with an inhibitory neuron via excitatory synapses. Throughout training, when an excitatory neuron fires, it increases the likelihood that its paired inhibitory neuron is activated, which then suppresses the activity of all other excitatory neurons. This competition produces a soft winner-take-all response and promotes specialization, allowing different neurons to respond to different input patterns. 
However, variations in input statistics can still cause some neurons to fire more frequently than others. To mitigate this imbalance, an adaptive firing threshold is used of the form $v_{thres} + \theta$, where the threshold offset $\theta$ is increased after each spike and then decays exponentially over time. This homeostatic mechanism raises the firing threshold of frequently active neurons, helping balance neuronal activity across the network. After training, labels are assigned to excitatory neurons by
presenting a subset of the training samples again and recording their responses. Each neuron is assigned to the class that produces its highest mean response across these samples.
The excitatory neurons are then partitioned into labeled groups corresponding to the target classes. During testing, new inputs are applied to the network, and the
mean firing activity of the neurons within each labeled group is computed. The predicted class is the one associated with the group exhibiting the highest mean activity.

At the end of each local training round, the selected clients transmit the input-to-excitatory layer weights and the excitatory neuron threshold offsets $\theta$ to the server. The server aggregates both sets of parameters and broadcasts the resulting global model parameters back to the clients. Thus, for STDP-training, $M_i^{(r)}$ in Section \ref{subsec:basic_fl} comprises both the model weights and the neuron threshold offsets.    

The samples in the client local datasets are ordered. At each local round, each selected client presents to the SNN $S\approx\frac{S_b}{PR}$ samples from its local dataset $\mathcal{D}_i$, where $S_b=2\cdot10^{5}$ is the simulation budget for the FL run. For IID partitioning, $|\mathcal{D}_i|=\frac{|\mathcal{D}|}{N} =\frac{6\cdot10^{4}}{N}$, and, thereby, $S$ corresponds to $\frac{10^{3}}{3}\cdot\frac{N}{PR}\%$ of the local dataset. For non-IID partitioning, $|\mathcal{D}_i|$ varies between clients. The same $S$ therefore represents a different percentage of the local dataset for each client. At the next round in which a client participates, it presents the next $S$ samples. After reaching the end of its dataset, it starts again from the beginning. On average, a client under IID partitioning presents $\frac{P}{N}RS$ images during the FL run, approximately $3.33$ times the size of its local dataset.

We consider $R=100$, and $N/P\in \{1/1, 5/5, 10/2, 20/5, 100/10, 150/15, 200/20\}$. STDP training has no loss function and no gradient steps, so the local epochs $E$ of the surrogate-gradient backpropagation experiments do not apply.
 
Fig.~\ref{fig:stdp-results} reports accuracies evaluated on 1,000 test images, ranging between $83.3\%$ and $91.4\%$. Under IID partitioning, accuracy decreases from $91.4\%$ at $1/1$ to $84.6\%$ at $200/20$, although not monotonically, and at $10/2$ it is improved by 1.6~pp. Non-IID partitioning gives lower accuracy in all configurations except $5/5$, with the largest gap of $6.2$~pp at $10/2$.

\subsection{Hierarchical FL}\label{subsec:hierarchical-results}

\begin{figure*}[!t]
\centering
\includegraphics[width=\textwidth]{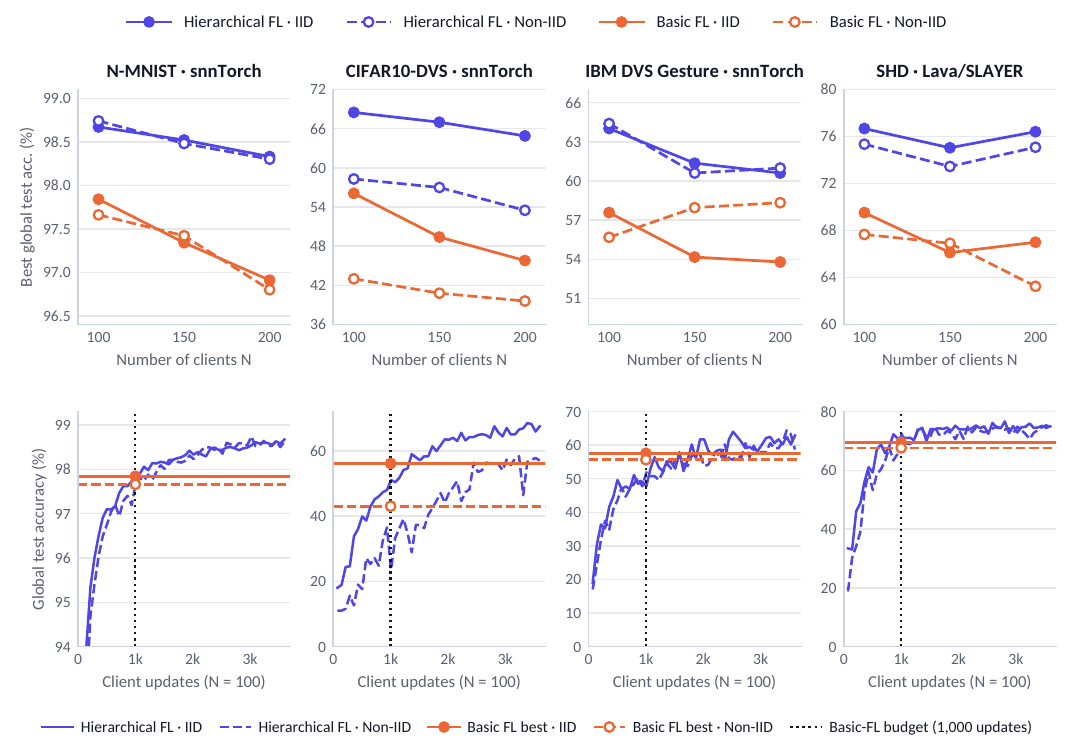}
\caption{Hierarchical vs. basic FL.}
\label{fig:hfl-results}
\end{figure*}
\label{subsec:hfl-results}

We evaluate hierarchical FL with $N_e=3$ edge servers, $R_g=50$ global rounds, and $R_e=8$ edge-local rounds, so that each edge server performs $R_gR_e=400$ edge-local rounds. Clients are assigned to edge servers in consecutive order, rather than being randomly distributed. The clients are divided among the edge servers so that each server receives roughly the same number of clients. In particular, the first $N \bmod N_e$ edge servers receive $n_{e_i}=\left\lfloor \frac{N}{N_e} \right\rfloor+1$ and the remaining ones receive $n_{e_i}=\left\lfloor \frac{N}{N_e} \right\rfloor$, which guarantees that the difference in the number of clients assigned to any two edge servers is at most one. In each edge-local round, every edge server selects roughly 10\% of the clients assigned to it, i.e., $\rho_i=0.1$. We consider $N\geq100$ so that the number of clients per edge server is $n_{e_i}\geq 33$ and, thereby, $\left\lfloor \rho_i n_{e_i} \right\rfloor \geq 3$ clients are selected within each edge group at each round.

The experiments are conducted across all case studies using neuromorphic datasets. The SNNs for N-MNIST, IBM DVS Gesture, and CIFAR10-DVS are trained using snnTorch, while the SHD SNN is trained using Lava/SLAYER. All SNNs are trained using backpropagation. We consider both IID and non-IID data partitioning.

The upper plots of Fig.~\ref{fig:hfl-results} compare hierarchical FL with the basic FL results of Fig.~\ref{fig:sync-results} at the same total number of clients, $N=\{100, 150, 200\}$. For basic FL, the corresponding configurations are $N/P \in \{100/10, 150/15, 200/20\}$. Hierarchical FL consistently achieves higher best accuracy across all configurations. The improvements are substantial exceeding 5~pp for IBM DVS Gesture, CIFAR10-DVS, and SHD, but relatively modest for N-MNIST. For example, at $N=100$, hierarchical FL improves accuracy by $12.4$~pp and $15.3$~pp for CIFAR10-DVS under IID and non-IID settings, respectively, compared with only $0.83$~pp and $1.08$~pp, respectively, for N-MNIST.

The higher accuracy achieved by hierarchical FL compared with basic FL comes at the cost of a larger number of client model updates, resulting in increased training time. For instance, at $N=100$, this gives $P_e=|\mathcal{P}_i^{(gr)}| =
3$ participants per edge-local round for each edge server. Hierarchical FL performs in total $R_gN_eP_eR_e=50\times 3\times 3\times 8=3{,}600$ client model updates compared with $PR=100 \times 10=1{,}000$ for basic FL. The bottom row of Fig.~\ref{fig:hfl-results} plots hierarchical FL accuracy against the number of model updates for $N=100$. Within the basic FL budget of $1{,}000$ updates ($13$ global rounds, $936$ model updates), hierarchical FL matches the best accuracy achieved by basic FL on SHD, but not on the other case studies. For instance, on CIFAR10-DVS under IID partitioning, hierarchical FL achieves an accuracy of $48.0\%$, compared with the best basic FL accuracy of $56.1\%$. For the other case studies, hierarchical FL requires between $1{,}008$ and $1{,}800$ model updates to surpass the accuracy achieved by basic FL.

At $N=100$, the total communication volume of basic FL is $2PR|M|=2{,}000|M|$, whereas for hierarchical FL it amounts to $2N_eR_g|M|=300|M|$ for the cloud-edge exchanges and $2N_eP_eR_e|M|=144|M|$ for the edge-client exchanges per round, i.e., a total of $(300+144 \times 50)|M|=7{,}500|M|$ exchanges. Cloud traffic is therefore $6.7\times$ lower than in basic FL, whereas total traffic is $3.75\times$ higher. If hierarchical FL stops once it reaches the best accuracy of basic FL, i.e., after $11$-$25$ global rounds, its cloud traffic is $66$-$150|M|$ instead of $2{,}000|M|$ for basic FL.

\subsection{Heterogeneous FL}\label{subsec:hetero-results}

\begin{figure*}[!t]
\centering
\includegraphics[width=\textwidth]{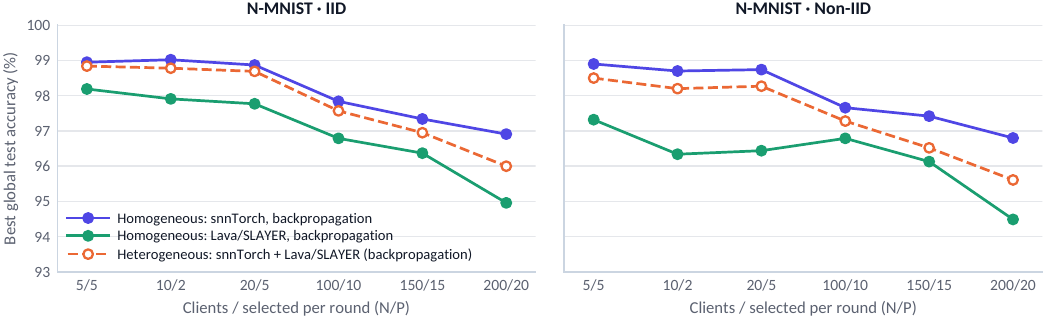}
\caption{FL with heterogeneous clients using different SNN training frameworks vs. basic FL with homogeneous clients.}
\label{fig:hetero-backend}
\end{figure*}

\begin{figure*}[!t]
\centering
\includegraphics[width=\textwidth]{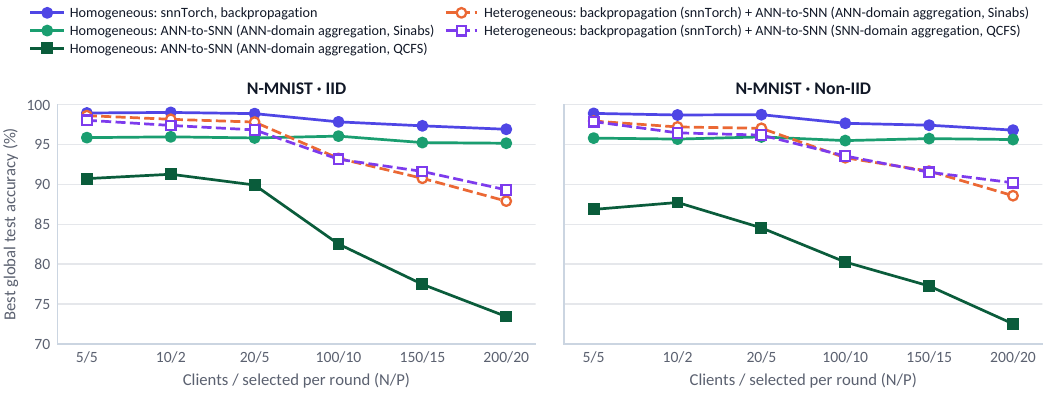}
\caption{FL with heterogeneous clients using different SNN training algorithms vs. basic FL with homogeneous clients.}
\label{fig:hetero-algorithm}
\end{figure*}
\label{subsec:hetero-results}

We evaluate the SNN training framework and training algorithm heterogeneity FL modes for N-MNIST.

\subsubsection{SNN training framework heterogeneity}

Clients with even IDs use snnTorch, while those with odd IDs use Lava/SLAYER. The server maintains the global model in snnTorch format. All clients share the same SNN model shown in Fig.~\ref{fig:arch-nmnist}. Fig.~\ref{fig:hetero-backend} compares this heterogeneous FL setting against basic FL with homogeneous clients in Fig.~\ref{fig:sync-results}, where all clients use either snnTorch or Lava/SLAYER. As seen, under both IID and non-IID data partitioning, the heterogeneous FL achieves an accuracy in between the homogeneous references. Its gap with respect to homogeneous clients using snnTorch increases with $N/P$. This demonstrates that heterogeneous FL performs well despite the server aggregating weights from two groups of clients that optimize their models using different neuron dynamics, optimizers, and loss functions, as detailed in Table \ref{tab:snn_parameters}. 

\subsubsection{SNN training algorithm heterogeneity}

We run basic FL with homogeneous clients using (a) backpropagation training in snnTorch, (b) ANN-to-SNN conversion with ANN-domain aggregation and Sinabs conversion, and (c) ANN-to-SNN conversion with ANN-domain aggregation and QCFS conversion. We also run heterogeneous FL where clients use (d) backpropagation training in snnTorch and ANN-to-SNN conversion with ANN-domain aggregation and Sinabs conversion and (e) backpropagation training in snnTorch and ANN-to-SNN conversion with SNN-domain aggregation and QCFS conversion. 

In heterogeneous modes, clients with even IDs use backpropagation training in snnTorch, while clients with odd IDs use ANN-to-SNN training. 

In ANN-to-SNN training, the ANN model shares the same architecture as in Fig.~\ref{fig:arch-nmnist} with the intensity channel duplicated across the two polarity channels. Neurons use ReLU activations (QCFS activations for QCFS conversion) and predefined target activation values. In heterogeneous ANN-domain aggregation, the ANN weight updates are scaled by a factor $2/T$. 

In homogeneous settings, ANN-to-SNN clients train on N-MNIST with each sample accumulated into a single frame and divided by $T$. In heterogeneous settings, snnTorch clients train on N-MNIST, whereas ANN-to-SNN clients train on MNIST with MNIST frames reshaped to the N-MNIST input size from $28\times28$ to $34\times34$ using zero-padding. The converted SNNs are evaluated on the N-MNIST test set.

The comparison of these experiments under IID and non-IID data partitioning and different $N/P$ is illustrated in Fig.~\ref{fig:hetero-algorithm}. For homogeneous FL, we observe that backpropagation-based training achieves higher accuracy than ANN-to-SNN conversion. Among the conversion approaches, Sinabs achieves higher accuracy than QCFS, which exhibits a significant accuracy drop starting at $20/5$. For heterogeneous FL, at any $N/P$, the accuracy remains relatively close across different aggregation domains and conversion methods. ANN-domain aggregation achieves slightly higher accuracy up to $N/P=100/10$, whereas SNN-domain aggregation provides a slight advantage beyond this point. The accuracy of heterogeneous FL remains close to that of the homogeneous backpropagation reference, i.e., above $96\%$, up to $20/5$. Beyond this point, accuracy gradually decreases, reaching a gap of approximately 8~pp at $200/20$. Furthermore, up to $20/5$, heterogeneous FL outperforms both homogeneous ANN-to-SNN configurations and consistently achieves higher accuracy than homogeneous ANN-to-SNN training with ANN-domain aggregation and QCFS conversion. 

\begin{figure*}[!t]
  \centering
  \includegraphics[width=0.80\textwidth]{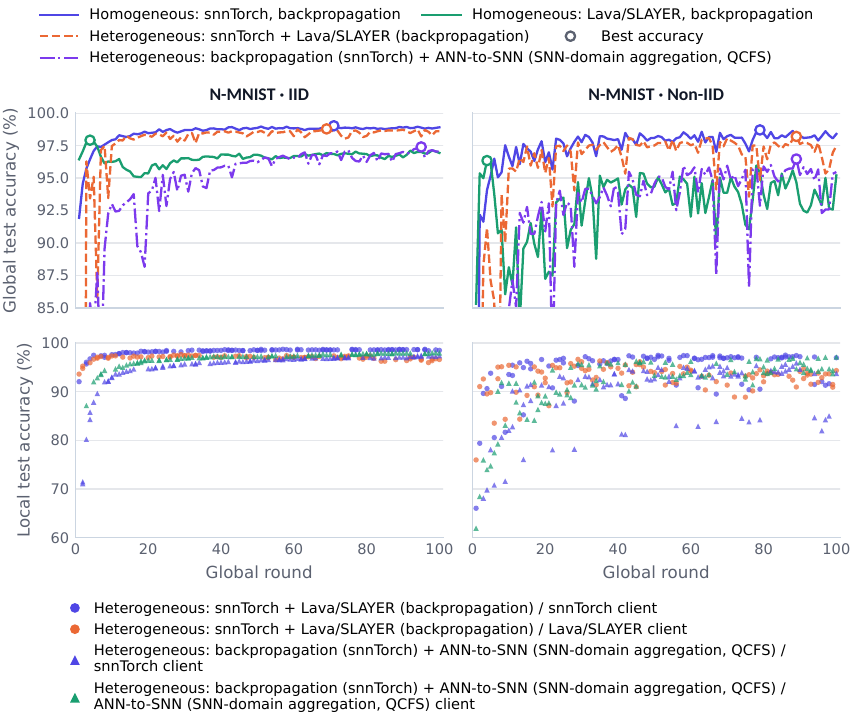}
  \caption{Global and local test accuracy across rounds for homogeneous and heterogeneous FL architectures.}
  \label{fig:sync-hetero}
\end{figure*}

Fig.~\ref{fig:sync-hetero} illustrates the per-round behavior for $N/P=10/2$ under IID and non-IID data partitioning for (a) homogeneous FL with snnTorch or Lava/SLAYER clients, (b) heterogeneous FL with snnTorch and Lava/SLAYER clients, and (c) heterogeneous FL with clients using backpropagation-based training and ANN-to-SNN conversion with SNN-domain aggregation and QCFS conversion. The top subplots show the global model test accuracy, while the bottom subplots show the local test accuracy of the two clients participating in each round. As observed, FL with heterogeneous SNN training frameworks converges rapidly and reaches an accuracy close to that of the homogeneous FL snnTorch baseline. In contrast, FL with heterogeneous SNN training algorithms converges more slowly and achieves a best accuracy that is 1.6--2.2~pp lower. Under non-IID data partitioning, we observe fluctuations in accuracy across rounds, which are more pronounced in the heterogeneous FL configurations, particularly when clients use different SNN training algorithms. This instability is also reflected in the local testing accuracy, which exhibits substantial variance across clients and rounds, thereby affecting the stability of the global model.

\subsection{Asynchronous FL}\label{subsec:async-results}

\begin{figure*}[!t]
\centering
\includegraphics[width=\textwidth]{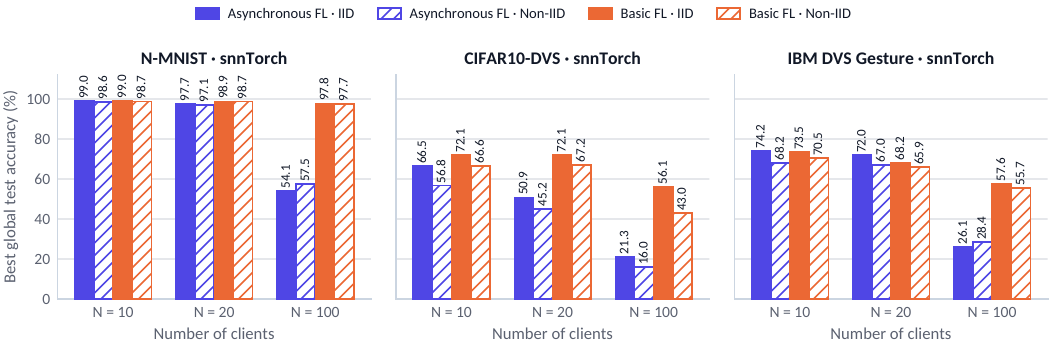}
\caption{Asynchronous FL vs. basic FL.}
\label{fig:async-results}
\end{figure*}

We evaluate asynchronous FL with snnTorch clients on N-MNIST, CIFAR10-DVS, and IBM DVS Gesture under IID and non-IID partitioning, using $N\in\{10,20,100\}$. Clients transmit full model parameters to the server.

Timing is simulated with a discrete event clock rather than measured. The clock is dimensionless and starts at zero. Whenever a local training task starts at the $i$-th client, the client is assigned an integer duration $T_{tr}^i$ drawn uniformly from $\{1,\dots,5\}$. When the $i$-th client completes training, the server clock advances to the start time of its task plus $T_{tr}^i$. We consider that the duration $T_{tr}^i$ covers the whole interval between the reception of the global model by the client and the arrival of the client model update at the server. Thus, the staleness $s_i^{(r)}$ of a client update equals the duration of its task $T_{tr}^i$, and $\beta(t_i^{(r)})$ in Eq.~(\ref{Eq:staleness}) ranges from $0.0067$ (duration $5$) to $0.27$ (duration $1$). The server buffers $B=5$ updates and incorporates them sequentially with the utility function of Eq. (\ref{eq:utility_function_async}), where $\gamma=0.5$. A single run performs $R=100$ aggregation rounds of $B$ updates, i.e., $RB=500$ client updates, independently of $N$.

Fig.~\ref{fig:async-results} presents the best global model test accuracies obtained with asynchronous FL and compares them with those of basic FL with synchronous clients. Specifically, asynchronous FL configurations with $N=\{10, 20, 100\}$ are compared with basic FL configurations having corresponding $N/P=\{10/2,20/5,100/10\}$. 

Asynchronous FL reaches the accuracy of basic FL for the N-MNIST and IBM DVS Gesture for configurations $N=\{10, 20\}$. For CIFAR10-DVS, however, there is an accuracy drop of $5.6$~pp and $9.8$~pp at $N=10$, and an even larger drop at $N=20$. In general, the accuracy drop increases with $N$ and, for all three case studies, becomes particularly pronounced at $N=100$. For example, for N-MNIST under non-IID, accuracy drops from $98.56\%$ at $N=10$ to $97.11\%$ at $N=20$ and $57.49\%$ at $N=100$. 

To better understand this behavior, we first note that the two approaches operate under different training budgets. In a single run, basic FL performs $RP$ client updates, whereas asynchronous FL performs $RB$ updates, yielding a ratio of $P/B=P/5$. For the three configurations $N/P=\{10/2,20/5,100/10\}$, the corresponding ratios are $P/B=\{2/5,1,2\}$. Thus, as $N$ increases, the number of clients participating $P$ in each basic FL round also increases. In particular, for $N=100$, basic FL performs twice as many client updates as asynchronous FL. Consequently, basic FL benefits from twice the training effort in this configuration. On the other hand, the asynchronous FL utility coefficient in Eq.~(\ref{eq:utility_function_async}) decreases with $N$. Its median drops from $0.039$ to $0.015$ and then to $0.001$ across the configurations with $N=\{10,20,100\}$. To identify the main reasons contributing to this reduction, we examine the individual factors of the utility function. The sample-ratio factor in Eq.~(\ref{Eq:psi}) decreases with $N$, as each client holds a progressively smaller fraction of the overall dataset. Conversely, the staleness factor in Eq.~(\ref{Eq:staleness}) increases with $N$. This is because, for a fixed budget of 500 updates, a larger number of concurrently training clients allows updates to reach the server earlier. The number of clock ticks at the end of training is $184$, $84$, and $16$ for $N=\{10,20,100\}$, respectively. Meanwhile, the median spike-rate factor in Eq.~(\ref{Eq:zeta})  decreases from $18.9$ at $N=10$ to $7.0$ at $N=100$ by a factor of $2.7$, whereas the median sample-ratio factor decreases by a factor of about $10$.  Overall, the sample-ratio factor has the strongest influence on the utility coefficient. At $N=100$, the resulting median coefficient of $0.001$ assigns an incoming client model a weight of only $0.1\%$ in each aggregation step according to Eq. (\ref{Eq:model_updates_AFL}). As a result, despite processing 500 client updates, the global model evolves very slowly, leading to stagnated training and, ultimately, poor global model accuracy at the end of the run.

\subsection{Vertical FL}
\label{subsec:vfl-results}

We evaluate the split and no-split vertical FL architectures described in Section~\ref{subsec:vertical-fl} for N-MNIST and CIFAR10-DVS. The SNN models for the split mode are shown in Figs. \ref{fig:vfl-split-nmnist}-\ref{fig:vfl-split-cifar} and for the no-split mode in Figs. \ref{fig:vfl-nosplit-nmnist}-\ref{fig:vfl-nosplit-cifar}. Regarding the split mode, the cut is between the last convolutional layer and the first fully-connected layer, thus the bottom models held by the clients contain the convolutional part and the top model held by the server contains the fully-connected part. The server flattens the feature maps received from each client and concatenates the resulting neuron outputs to form the input to the first fully-connected layer.

The SNN models are trained using backpropagation in snnTorch. We consider $R=100$, where each round corresponds to one pass over the training set, and $N\in\{1,2,3,4\}$. Here, $N=1$ corresponds to centralized learning with a single client possessing all features. In split mode, the model is partitioned between the client and the server, similarly to split computing, where different parts of a neural network are deployed on separate devices to distribute the computational and memory requirements. Increasing $N$ reduces the input tensor width and number of features available to each client, while the convolutional channel counts and kernel sizes remain unchanged. 

\begin{figure}[!t]
\centering
\includegraphics[width=\linewidth]{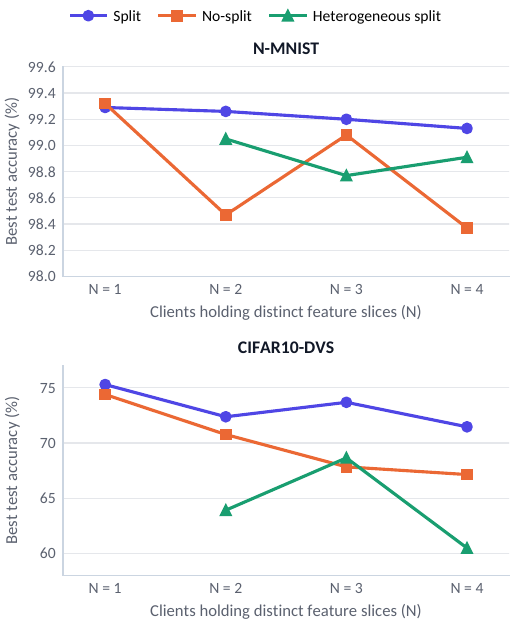}
\caption{Homogeneous and heterogeneous vertical FL vs. centralized learning with a single client possessing all features ($N$=1).}
\label{fig:vfl-results}
\end{figure}

The results are demonstrated in Fig.~\ref{fig:vfl-results}. At $N=1$, the small accuracy difference between the split and no-split modes is attributable to training randomness, as the two results correspond to independent training runs. For N-MNIST, the split mode maintains stable accuracy across $N$, with a maximum decrease at $N=4$ of only $0.16$~pp relative to the centralized learning baseline. The no-split mode exhibits minor fluctuations, but the accuracy loss remains below $1$~pp overall. For CIFAR10-DVS, the split mode keeps the accuracy loss within $4$~pp of the baseline, whereas the no-split mode exhibits a progressively larger accuracy loss as $N$ increases, reaching $7.26$~pp at $N=4$. Overall, the split mode demonstrates greater stability than the no-split mode and achieves higher accuracy for all values of $N$.

A possible explanation for this behavior lies in the way the two modes process and combine client outputs. In split mode, the server combines the intermediate feature representations received from all clients and feeds them to a trainable fully connected layer that produces the final class prediction. In contrast, in no-split mode, each client independently maps its input to class predictions, which are subsequently summed at the server. Consequently, the server cannot learn interactions between features originating from different clients in no-split mode, whereas such interactions can be captured by the trainable fully connected layer in split mode.

Regarding the influence of $N$, we observe that, for CIFAR10-DVS in split mode, the total number of outputs received from the clients is smaller at $N=4$ than at $N=1$. This results in a smaller input layer at the server and, consequently, fewer trainable synapses overall. The reduced number of trainable parameters may limit the server's capacity to learn feature interactions, potentially explaining the accuracy degradation as the number of clients increases.

The two modes also differ in their communication requirements. In split mode, at each timestep, the clients transmit a number of values equal to the sum of the feature map sizes of their last convolutional layers. They subsequently receive the same number of gradients from the server. In contrast, in no-split mode, clients transmit a substantially smaller number of values, corresponding to the number of classes per timestep, and receive an equal number of gradients. For example, for CIFAR10-DVS with $N=3$, split mode requires the transmission of $147{,}456$ values per sample in each direction, whereas no-split mode requires only $480$. Thus, no-split mode offers a substantially lower communication overhead, while split mode incurs higher communication costs to enable the server-side training of a fully-connected layer that can learn interactions between features from different clients.

\subsection{Hierarchical/asynchronous/heterogeneous FL}\label{subsec:hier-async-results}

\begin{figure}[!tb]
  \centering
  \includegraphics[width=1.0\linewidth]{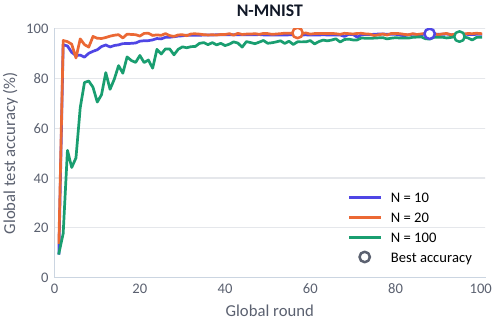}
  \caption{Hierarchical/asynchronous/heterogeneous FL.}
  \label{fig:async-hetero}
\end{figure}

We evaluate hierarchical, heterogeneous, asynchronous FL on the SNN model of Fig.~\ref{fig:arch-nmnist} trained on N-MNIST using non-IID data partitioning. For the different configurations, we use the same settings as in Sections~\ref{subsec:hierarchical-results}, \ref{subsec:hetero-results}, and \ref{subsec:async-results}. Specifically, we consider $N=\{10, 20, 100\}$ clients, $N_e=3$ edge servers, $R_g=100$ global rounds, and $R_e=8$ edge-local rounds. Heterogeneity is introduced at the client level through the use of different SNN training frameworks: clients with even IDs use snnTorch, whereas those with odd IDs use Lava/SLAYER. The server maintains the global model in snnTorch format. Regarding asynchronicity, we use $B=\min \{5,n_{e_i}\}$, that is, $B=5$ or is capped at the number of clients $n_{e_i}$ per edge server if $n_{e_i}<5$, the sample-ratio factor is normalized within each edge group, the spike-rate history is reset at the start of each global round, and the used timings that define the staleness factor are those described in Section~\ref{subsec:async-results}. The results shown in Fig.~\ref{fig:async-hetero} demonstrate that the best accuracies are $97.9\%$, $98.3\%$, and $96.8\%$ for $N=10$, $20$, and $100$, respectively, thus the baseline centralized learning accuracy is largely maintained.

\subsection{Heterogeneous/vertical FL}
\label{subsec:vfl-hetero-results}

We evaluate heterogeneous split-mode vertical FL on N-MNIST and CIFAR10-DVS, considering $R=100$ communication rounds and $N\in \{2,3,4\}$ clients. The SNN architectures are illustrated in Figs. \ref{fig:vfl-het-nmnist} and \ref{fig:vfl-het-cifar} for N-MNIST and CIFAR10-DVS, respectively. We consider heterogeneity in both the SNN training frameworks and model architectures. Specifically, clients with even IDs use snnTorch, whereas those with odd IDs use Lava/SLAYER, while the server implements the top model using snnTorch. For N-MNIST, the two client groups employ different SNN architectures: snnTorch clients use two convolutional layers followed by pooling, whereas Lava/SLAYER clients use three convolutional layers with strided downsampling. As a result, the server combines feature representations of different dimensions across clients. For CIFAR10-DVS, the clients employ different pooling operations, while the server additionally incorporates BNTT after its first fully connected layer.

The corresponding accuracy curves are reported in Fig.~\ref{fig:vfl-results}, comparing heterogeneous and homogeneous vertical FL architectures. The accuracy gap ranges from approximately $0.2$ to $0.4$~pp for N-MNIST and from $5.0$ to $11.0$~pp for CIFAR10-DVS. Thus, heterogeneity has a negligible impact on N-MNIST accuracy, which remains comparable to that of the homogeneous architecture and the baseline. In contrast, a more pronounced accuracy degradation is observed for CIFAR10-DVS. This difference suggests that the combination of distinct SNN architectures, neuron models, surrogate gradients, and optimizers across the two client groups, as detailed in Table~\ref{tab:snn_parameters}, has a substantially greater impact on CIFAR10-DVS than on N-MNIST.

\section{Conclusion}
\label{sec:conclusion}

We presented \textit{Spike-FL}, an open-source framework for FL with SNN clients. It brings together multiple FL architectures, SNN frameworks, training algorithms, and use cases within a unified implementation. Its user-friendly interface allows users to configure and execute experiments through a single command-line instruction, with flexible parameter settings enabling the exploration of different configurations and performance trade-offs. Furthermore, its modular and extensible design allows users to incorporate new FL architectures, SNN backends, models, training algorithms, client selection schedulers, and aggregation strategies. \textit{Spike-FL} has been validated across several FL scenarios, a representative subset of which is presented in this article. By providing a unified and extensible research platform, \textit{Spike-FL} aims to facilitate research on federated neuromorphic computing, an emerging paradigm that combines the collaborative learning capabilities of FL with the energy-efficiency potential of neuromorphic computing, and to foster the development and evaluation of novel SNN-based FL approaches.


\bibliographystyle{IEEE}
\bibliography{refs_AI.bib}

\end{document}